\documentclass[11pt]{article}

\usepackage[preprint]{acl}

\usepackage{times}
\usepackage{latexsym}
\usepackage{adjustbox}
\usepackage[T1]{fontenc}

\usepackage[utf8]{inputenc}
\newcommand{\noaux}{\textcolor{red}{$\times$}}

\usepackage{microtype}
\usepackage[edges]{forest}
\usepackage{tikz}
\usepackage{graphicx}

\providecommand{\eg}{\textit{e.g.}}

\definecolor{taxonomy-border}{RGB}{26,73,110}
\definecolor{taxonomy-fill}{RGB}{227,244,251}
\usepackage{inconsolata}
\usepackage[most]{tcolorbox}
\usepackage{xcolor}
\usepackage{enumitem}

\usepackage{tabularx}

\usepackage{array}

\definecolor{tableblue}{RGB}{26,73,110}
\definecolor{tablefill}{RGB}{227,244,251}

\newcommand{\cYes}{\textcolor{tableblue}{\(\checkmark\)}}
\newcommand{\cMaybe}{\textcolor{gray}{\(\circ\)}}
\newcommand{\cNo}{\textcolor{gray}{--}}

\newcolumntype{C}{>{\centering\arraybackslash}X}

\newcolumntype{Y}{>{\raggedright\arraybackslash}X}

\usepackage{booktabs}
\usepackage{multirow}
\usepackage[table]{xcolor}
\usepackage{makecell}
\usepackage{subcaption}
\usepackage{amsmath}
\usepackage{amssymb}
\usepackage{pifont}

\title{Beyond Static Policies: Deployment-Time Intelligence Across the Execution Timeline of Vision-Language-Action Models}

\author{
    \textbf{Xuan Dong}\thanks{These authors contributed equally.},
    \textbf{Tianhao Niu}\footnotemark[1],
    \textbf{Zhe Han},
    \textbf{Qingfu Zhu}\thanks{Corresponding author.},
    \textbf{Wanxiang Che}
    \\
    Harbin Institute of Technology
    \\
    \texttt{\{xd,thniu,zhan,qfzhu,car\}@ir.hit.edu.cn}
}

\begin{document}
\maketitle
\begin{abstract}
Vision-Language-Action (VLA) models map visual observations and language instructions into executable robot actions. Recent progress has mainly strengthened the underlying policy through larger models, broader data, stronger pretraining, and more expressive action representations. However, reliable closed-loop deployment depends not only on the learned observation-to-action mapping, but also on how the policy is invoked, guided, evaluated, and updated as observations and feedback unfold. Existing VLA surveys largely focus on policy construction and optimization, leaving deployment-time mechanisms without a unified treatment. We introduce deployment-time intelligence as a unified perspective and organize the literature into five families: (i) \textbf{thinking}, which expands explicit or implicit reasoning before action generation, (ii) \textbf{inference steering and decoding}, which steers representations, action distributions, or generation processes, (iii) \textbf{verification}, which selects, filters, or commits actions before execution, (iv) \textbf{adaptation}, which modifies behavior through scheduling, feedback, or online improvement, and (v) \textbf{deployment-state reuse}, which uses internal memory and external demonstrations, skills, and knowledge across steps or episodes. We further discuss future directions toward robust VLA harnesses and self-evolving VLA agents.
\end{abstract}

\begin{figure*}[t]
    \centering
    \includegraphics[width=\textwidth]{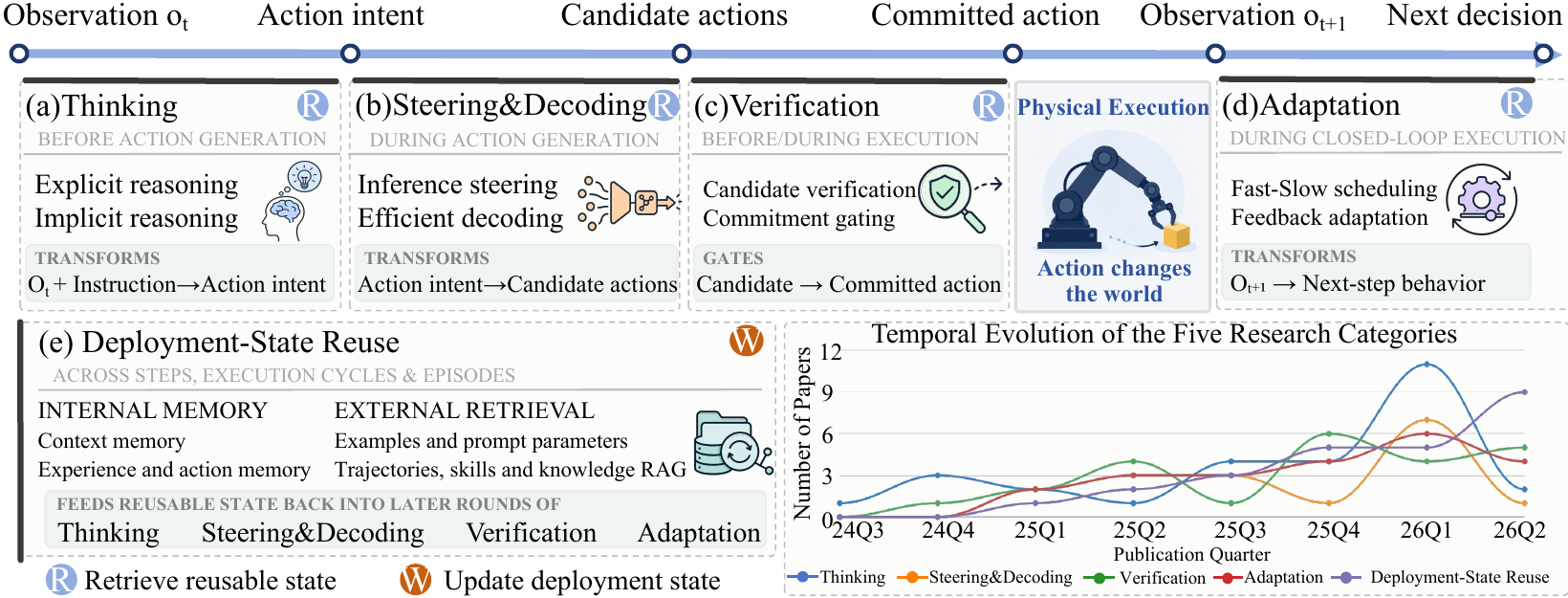}
    \caption{
        Overview of deployment-time intelligence for Vision-Language-Action models.
        The execution timeline covers \textbf{Thinking}, \textbf{Inference Steering and Decoding},
        \textbf{Verification}, and \textbf{Adaptation}, while
        \textbf{Deployment-State Reuse} operates across steps, execution cycles, and episodes.
        The bottom-right panel summarizes the temporal evolution of the five research categories.
    }
    \label{fig:deployment_time_overview}
    \vspace{-3mm}
\end{figure*}

\section{Introduction}
\label{sec:introduction}

Vision-Language-Action (VLA) models have become a central paradigm for embodied intelligence by connecting visual perception, language understanding, and robot control in a unified policy. Given image observations, language instructions, and robot states, a VLA model predicts executable actions in the form of action tokens, continuous control vectors, or action chunks. This formulation has enabled substantial progress in robotic manipulation and embodied decision making, especially as larger vision-language backbones, broader robot datasets, action tokenization schemes, and generative action heads have been integrated into policy learning. Recent surveys have systematically reviewed VLA models from broad perspectives, including architectures, training strategies, datasets, evaluation protocols, and applications for embodied AI and robotic manipulation~\cite{Ma_2026,li2025surveyvisionlanguageactionmodelsembodied,sapkota2026visionlanguageactionvlamodelsconcepts,din2025visionlanguageactionmodels}, while complementary studies have focused on specific policy-centric dimensions such as action representations, data engines, efficiency, safety, and world-model integration~\cite{zhong2025surveyvisionlanguageactionmodelsaction,guan2025efficientvisionlanguageactionmodelsembodied,wang2026visionlanguageactionroboticssurveydatasets,li2026visionlanguageactionsafetythreatschallenges,wang2026worldactionmodelsfrontier}. Together, these works have clarified the rapid development of VLA models as foundation policies for embodied control. 
A detailed comparison with general and dimension-specific VLA surveys
is provided in Appendix~\ref{app:related_surveys}.
Yet their organizing perspectives remain predominantly centered on policy construction and optimization.

Consequently, the closed-loop process of perception, action, and environmental feedback that unfolds after a policy is deployed has not yet become a primary axis for organizing the field. In the broader LLM and VLM literature, inference-time thinking, steering, verification, adaptation and deployment-state
reuse have already been systematically studied as ways to extend model capabilities beyond fixed training~\cite{xiao2024modeladaptationtesttime,zhang2025surveytesttimescalinglarge,welleck2024decodingmetagenerationinferencetimealgorithms,dong2024surveyllminferencetimeselfimprovement,venktesh2025trustverifysurveyverification,dong2025adaptingvisionlanguagemodelslabels}. These questions take on a distinct form in VLA systems because outputs become physical actions that alter future observations. Deployment-time mechanisms must therefore consider physical feasibility, action commitment, feedback delay, and error propagation. VLA deployment therefore forms a temporally coupled decision process with multiple intervention points, spanning thinking before action generation, inference steering and decoding during action generation, verification before execution, adaptation to environmental feedback, and deployment-state reuse across time. Despite rapid progress across these stages, the VLA literature still lacks a unified account of deployment-time mechanisms along the execution timeline.

To fill this gap, we introduce the perspective of \textbf{deployment-time intelligence across the execution timeline} for VLA models. Rather than treating VLA inference as a single observation-to-action forward pass, we organize recent work along the temporal structure of a deployed execution loop. This perspective yields five families of methods: \textbf{Thinking} expands computation before action generation; \textbf{Inference Steering and Decoding} controls representations, action distributions, and generation processes; \textbf{Verification} evaluates and commits candidate actions; \textbf{Adaptation} changes future behavior according to execution feedback; and \textbf{Deployment-State Reuse} provides persistent information across steps and episodes. Beyond categorization, this execution-time view connects deployment conditions with appropriate intervention mechanisms, providing a framework for analyzing how reliable VLA agents should allocate reasoning, control, feedback, verification and reusable state.

This survey makes three main contributions. First, we formulate \emph{deployment-time intelligence} for VLA models and distinguish a trained VLA policy from a deployed VLA agent, whose behavior is shaped by mechanisms operating throughout closed-loop execution. Second, we develop a unified taxonomy along the execution timeline, covering five families: \textbf{Thinking}, \textbf{Inference Steering and Decoding}, \textbf{Verification}, \textbf{Adaptation}, and \textbf{Deployment-State Reuse}. For each family, we synthesize representative methods, clarify their intervention points and technical roles, and highlight the connections and boundaries among them. Third, we identify key challenges for integrating these mechanisms into reliable deployment systems and discuss future directions toward robust VLA harnesses and self-evolving VLA agents.

The remainder of this survey is organized as follows. Section~\ref{sec:formulation} introduces the problem formulation and execution timeline. Sections~\ref{sec:thinking}--\ref{sec:deployment_state_reuse} review the five families of deployment-time intelligence, covering reasoning before action generation, control of action generation, execution verification, feedback-driven adaptation, and state reuse across time. 
Section~\ref{sec:future_directions} discusses future directions,
and Section~\ref{sec:conclusion} concludes the survey.

\section{Deployment-Time Intelligence: Problem Formulation}
\label{sec:formulation}

We distinguish a standard VLA policy from a deployed VLA agent and organize deployment-time mechanisms by their intervention points in closed-loop execution.

\tikzstyle{my-box}=[
    rectangle,
    draw=taxonomy-border,
    rounded corners,
    text=black,
    text opacity=1,
    minimum height=1.35em,
    minimum width=4.2em,
    inner xsep=3pt,
    inner ysep=2.5pt,
    align=left,
    line width=0.75pt,
    fill=white,
]

\tikzstyle{leaf}=[
    my-box,
    fill=taxonomy-fill,
    draw=taxonomy-border,
    minimum height=1.35em,
    minimum width=4em,
    align=left,
    font=\footnotesize\normalfont,
    inner xsep=3pt,
    inner ysep=3pt,
]

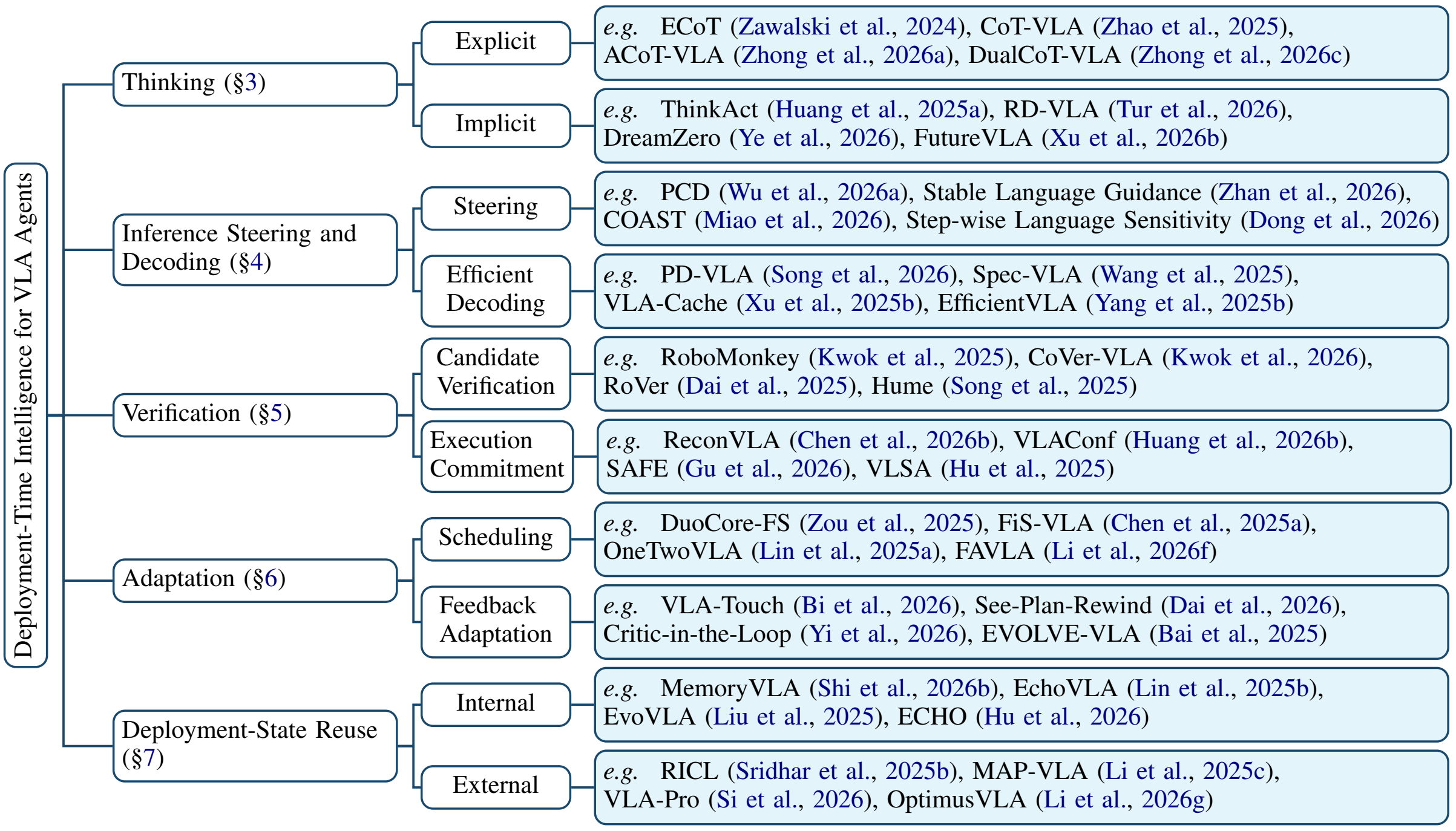
\begin{figure*}[t]
    \vspace{-2mm}
    \centering
    \resizebox{\textwidth}{!}{
        \begin{forest}
            forked edges,
            for tree={
                child anchor=west,
                parent anchor=east,
                grow'=east,
                anchor=west,
                base=left,
                font=\small\normalfont,
                rectangle,
                draw=taxonomy-border,
                fill=white,
                rounded corners,
                align=left,
                minimum height=1.35em,
                minimum width=4.2em,
                edge+={
                    taxonomy-border,
                    line width=0.8pt
                },
                s sep=2.5pt,
                l sep=8pt,
                inner xsep=3pt,
                inner ysep=2.5pt,
                line width=0.75pt,
                ver/.style={
                    rotate=90,
                    child anchor=north,
                    parent anchor=south,
                    anchor=center,
                    fill=white
                },
            },
            where level=1{
                font=\footnotesize\normalfont,
                fill=white,
                text width=8.6em,
            }{},
            where level=2{
                font=\footnotesize\normalfont,
                fill=white,
                minimum width=4.8em,
            }{},
            [
                Deployment-Time Intelligence for VLA Agents,
                ver
                [
                    {Thinking~(\S\ref{sec:thinking})}
                    [
                        Explicit
                        [
                            {\eg~
                            ECoT~\citep{zawalski2024robotic},
                            CoT-VLA~\citep{zhao2025cotvlavisualchainofthoughtreasoning},\\
                            ACoT-VLA~\citep{zhong2026acotvlaactionchainofthoughtvisionlanguageaction},
                            DualCoT-VLA~\citep{zhong2026dualcotvlavisuallinguisticchainthought}},
                            leaf,
                            text width=27em
                        ]
                    ]
                    [
                        Implicit
                        [
                            {\eg~
                            ThinkAct~\citep{huang2025thinkactvisionlanguageactionreasoningreinforced},
                            RD-VLA~\citep{tur2026recurrentdepthvlaimplicittesttime},\\
                            DreamZero~\citep{ye2026worldactionmodelszeroshot},
                            FutureVLA~\citep{xu2026futurevlajointvisuomotorprediction}},
                            leaf,
                            text width=27em
                        ]
                    ]
                ]
                [
                    {Inference Steering and\\
                    Decoding~(\S\ref{sec:inference_decoding})}
                    [
                        {Steering}
                        [
                            {\eg~
                            PCD~\citep{wu2026policycontrastivedecodingrobotic},
                            Stable Language Guidance~\citep{zhan2026stable},\\
                            COAST~\citep{miao2026contrastiveconceptoractivationsteering},
                            Step-wise Language Sensitivity~\citep{dong2026doeslanguagemattermultilingual}},
                            leaf,
                            text width=27em
                        ]
                    ]
                    [
                        {Efficient\\Decoding}
                        [
                            {\eg~
                            PD-VLA~\citep{song2026pdvlaacceleratingvisionlanguageactionmodel},
                            Spec-VLA~\citep{wang2025specvlaspeculativedecodingvisionlanguageaction},\\
                            VLA-Cache~\citep{xu2025vlacacheefficientvisionlanguageactionmanipulation},
                            EfficientVLA~\citep{yang2025efficientvlatrainingfreeaccelerationcompression}},
                            leaf,
                            text width=27em
                        ]
                    ]
                ]
                [
                    {Verification~(\S\ref{sec:verification})}
                    [
                        {Candidate\\Verification}
                        [
                            {\eg~
                            RoboMonkey~\citep{kwok2025robomonkey},
                            CoVer-VLA~\citep{kwok2026scaling},\\
                            RoVer~\citep{dai2025rover},
                            Hume~\citep{song2025hume}},
                            leaf,
                            text width=27em
                        ]
                    ]
                    [
                        {Execution\\Commitment}
                        [
                            {\eg~
                            ReconVLA~\citep{chen2026reconvla},
                            VLAConf~\citep{huang2026vlaconf},\\
                            SAFE~\citep{gu2026safe},
                            VLSA~\citep{hu2025vlsa}},
                            leaf,
                            text width=27em
                        ]
                    ]
                ]
                [
                    {Adaptation~(\S\ref{sec:adaptation})}
                    [
                        Scheduling
                        [
                            {\eg~
                            DuoCore-FS~\citep{zou2025asynchronous},
                            FiS-VLA~\citep{chen2025fast},\\
                            OneTwoVLA~\citep{lin2025onetwovla},
                            FAVLA~\citep{li2026favla}},
                            leaf,
                            text width=27em
                        ]
                    ]
                    [
                        {Feedback\\Adaptation}
                        [
                            {\eg~
                            VLA-Touch~\citep{bi2026vla},
                            See-Plan-Rewind~\citep{dai2026see},\\
                            Critic-in-the-Loop~\citep{yi2026critic},
                            EVOLVE-VLA~\citep{bai2025evolve}},
                            leaf,
                            text width=27em
                        ]
                    ]
                ]
                [
                    {Deployment-State Reuse\\
                    (\S\ref{sec:deployment_state_reuse})}
                    [
                        Internal
                        [
                            {\eg~
                            MemoryVLA~\citep{shi2026memoryvla},
                            EchoVLA~\citep{lin2025echovla},\\
                            EvoVLA~\citep{liu2025evovlaselfevolvingvisionlanguageactionmodel},
                            ECHO~\citep{hu2026echocontinuoushierarchicalmemory}},
                            leaf,
                            text width=27em
                        ]
                    ]
                    [
                        External
                        [
                            {\eg~
                            RICL~\citep{sridhar2025ricladdingincontextadaptability},
                            MAP-VLA~\citep{li2025mapvlamemoryaugmentedpromptingvisionlanguageaction},\\
                            VLA-Pro~\citep{si2026vlaprocrosstaskproceduralmemory},
                            OptimusVLA~\citep{li2026globalpriormeetslocal}},
                            leaf,
                            text width=27em
                        ]
                    ]
                ]
            ]
        \end{forest}
    }
    \caption{
        Taxonomy of deployment-time intelligence for VLA models.
    }
    \label{fig:deployment-time-vla-taxonomy-partial}
    \vspace{-3mm}
\end{figure*}

\subsection{VLA Policy and Agent}
\label{subsec:vla_policy_agent}

A standard Vision-Language-Action (VLA) policy maps visual observations, language instructions, and robot states to executable actions, represented as tokens, continuous control vectors, or action chunks. Representative models such as OpenVLA, $\pi_0$, and $\pi_{0.5}$ follow this formulation~\cite{pmlr-v270-kim25c,black2026pi0visionlanguageactionflowmodel,intelligence2025pi05visionlanguageactionmodelopenworld}:
\[
    a_t = \pi_\theta(o_t,l,s_t),
\]
where \(o_t\), \(l\), \(s_t\), and \(a_t\) denote the observation, instruction, robot state, and executed action at time \(t\). This policy-centric formulation captures the basic input--output interface but omits how actions are reasoned about, generated, verified, adapted, and supported by prior experience during deployment.

\begin{table*}[t]
\centering
\small
\setlength{\tabcolsep}{5pt}
\renewcommand{\arraystretch}{1.22}

\caption{
Compact comparison of the five families of deployment-time
intelligence. \cYes~denotes a typical or defining property,
\cMaybe~a method-dependent property, and \cNo~a generally
unnecessary property.
}
\label{tab:family_attribute_matrix}

\begin{tabularx}{
    \textwidth
}{
    @{}
    >{\raggedright\arraybackslash}p{3.15cm}
    C
    C
    C
    C
    C
    C
    @{}
}
\toprule

\textbf{Family}
&
\textbf{Stage}
&
\textbf{Target}
&
\shortstack{\textbf{Extra}\\\textbf{Train}}
&
\shortstack{\textbf{Aux.}\\\textbf{Module}}
&
\textbf{Feedback}
&
\shortstack{\textbf{Persistent}\\\textbf{State}}
\\

\midrule

\textbf{Thinking}
&
Pre-action
&
Plan / Latent
&
\cYes
&
\cMaybe
&
\cNo
&
\cNo
\\

\addlinespace[2pt]

\textbf{Inference Steering and Decoding}
&
Generation
&
Hidden / Action
&
\cNo
&
\cMaybe
&
\cNo
&
\cNo
\\

\addlinespace[2pt]

\textbf{Verification}
&
Pre-/mid-execution
&
Candidate / Horizon
&
\cNo
&
\cMaybe
&
\cMaybe
&
\cNo
\\

\addlinespace[2pt]

\textbf{Adaptation}
&
In-loop
&
Control / Policy
&
\cMaybe
&
\cMaybe
&
\cYes
&
\cMaybe
\\

\addlinespace[2pt]

\textbf{Deployment-State Reuse}
&
Cross-time
&
Memory / Resource
&
\cMaybe
&
\cYes
&
\cMaybe
&
\cYes
\\

\bottomrule
\end{tabularx}

\vspace{-2mm}
\end{table*}

We define \emph{deployment-time intelligence} as mechanisms whose primary function is invoked after a policy enters inference or execution. The definition depends on when the capability is used, not on whether it requires training. A mechanism may therefore be enabled through prior training or calibration, provided that it remains active during deployment. Generic policy pretraining or optimization alone lies outside our scope.

A \emph{VLA agent} combines a base policy with one or more deployment-time mechanisms. Its action is produced by
\[
    a_t =
    \mathcal{A}\big(
        o_t,l,s_t,\mathcal{D}_t;
        \pi_{\theta_t},\mathcal{M}
    \big),
\]
where \(\mathcal{A}\) denotes the deployment-time procedure, \(\mathcal{D}_t\) the evolving deployment state, and \(\mathcal{M}\) optional auxiliary mechanisms and resources. The deployment state may contain intermediate reasoning, candidate actions, verifier outputs, feedback, or retrieved experience. The policy parameters may remain fixed, \(\theta_t=\theta\), or be updated online. This formulation separates the learned policy from the broader procedure that coordinates its behavior during execution.

\subsection{Deployment-Time Execution Timeline}
\label{sec:execution_timeline}

Deployment-time intelligence can be organized into five intervention
stages along the temporal structure of VLA deployment.
Thinking expands reasoning before action generation,
Inference Steering and Decoding controls the process through which
actions are generated, Verification evaluates candidate actions and
determines their execution commitment, and Adaptation modifies
subsequent behavior as task states and execution feedback unfold.
Deployment-State Reuse operates at a broader temporal scale by
retaining or retrieving information across steps, execution cycles,
episodes, and external resources.

Figure~\ref{fig:deployment-time-vla-taxonomy-partial} further decomposes these
five families into their principal methodological directions.
Thinking is divided into explicit and implicit reasoning;
Inference Steering and Decoding into steering and efficient decoding;
Verification into candidate verification and execution commitment;
Adaptation into scheduling and feedback adaptation; and
Deployment-State Reuse into internal and external reuse.
These subdivisions provide the organizational structure for Sections~\ref{sec:thinking}--\ref{sec:deployment_state_reuse}, while also indicating when different intervention mechanisms are applicable during deployment.

\paragraph{Thinking: reasoning before action generation.}
Thinking refers to deployment-time mechanisms that expand the decision process before a VLA produces its final low-level actions. Rather than directly mapping the current observation and instruction to motor commands, these methods construct intermediate representations that support subsequent action generation. Explicit thinking exposes such representations as language plans, visual goals, action intentions, trajectories, affordance structures, or multimodal thought tokens. Implicit thinking performs similar predictive or planning computation through latent plans, recurrent refinement, world-model states, or video-action representations. The defining role of this stage is to enrich task understanding, spatial grounding, or forward prediction before the final action generation process begins.

\paragraph{Inference Steering and Decoding: controlling action generation.}
Inference steering and decoding intervenes in the computational process through which internal representations are converted into executable actions. It includes representation steering and contrastive decoding methods that modify hidden states, action distributions, or sampling signals, as well as efficient decoding methods that reduce redundant computation through parallel or speculative decoding, cache reuse, action reuse, and visual token compression. For autoregressive policies, the intervention may operate on action tokens, logits, or decoding caches. For diffusion and flow-based policies, it may operate on denoising trajectories, sampling schedules, or action-chunk generation. Temporal reuse in this category refers specifically to reusing short-lived computation or actions from immediately preceding control cycles, such as cached visual features, key--value states, or previously generated actions, when consecutive observations and motions change only slightly. It differs from Deployment-State Reuse, which preserves or retrieves persistent memories, demonstrations, skills, and knowledge over longer temporal horizons.

\paragraph{Verification: reliable action selection and execution commitment.}
Verification operates once one or more candidate actions or action sequences are available and the system must determine which behavior, if any, should be committed to execution. Candidate verification and selection methods compare, rank, refine, or reject alternative actions using VLM evaluators, value functions, reward models, critics, policy distributions, simulated outcomes, or logical constraints. Execution commitment methods estimate confidence, failure risk, safety, or the reliable horizon of an action chunk, thereby determining whether execution should proceed, be constrained, be shortened, or be interrupted. Verification is therefore not limited to checking a complete action before the first motor command. It also governs how much of a proposed behavior can be safely and reliably executed before the system observes the environment again.

\paragraph{Adaptation: scheduling, recovery, and online improvement.}
Adaptation concerns how a VLA system changes its subsequent behavior after entering closed-loop deployment. It responds to the current task stage, execution state, environmental changes, or feedback produced by previous actions. Execution-time scheduling methods coordinate slow reasoning and fast control, determine when different experts or sensory channels should be invoked, and adjust inference or control frequency according to deployment demands. Feedback-driven adaptation and recovery methods use visual progress, tactile and force signals, anomaly estimates, critic judgments, world-model predictions, or delayed rewards to correct actions, switch control pathways, trigger rollback, replan after failure, or update modules and policies online. Unlike verification, which primarily arbitrates the execution of currently proposed actions, adaptation changes the future control process in response to information that emerges during interaction.

\paragraph{Deployment-State Reuse: memory, retrieval, and skill accumulation.}
Deployment-State Reuse operates across a longer temporal horizon and provides reusable information to one or more of the preceding stages. Internal memory construction and experience evolution preserve information generated by the system's own interaction history, including observations, spatial maps, task progress, hidden states, successful action segments, and failure traces. External knowledge, tool use, and skill reuse instead draw on resources outside the current policy and its interaction history, such as demonstrations, trajectory repositories, prompt or parameter libraries, reusable skills, task manuals, recipes, and knowledge bases. The defining property of this family is that information beyond the current policy call is retained or retrieved to support later decisions, regardless of whether that information was accumulated during deployment or obtained from an external resource.

These categories identify deployment-time functions rather than
mutually exclusive modules. A deployed VLA agent may combine several
stages and exchange information among them throughout closed-loop
execution. Table~\ref{tab:family_attribute_matrix} contrasts the five
families by their temporal stages, intervention targets, and deployment
requirements. Appendix~\ref{app:taxonomy_assignment} formalizes the
non-exclusive assignment rules and boundary cases, while
Appendix~\ref{app:full_taxonomy} provides the full taxonomy and
chronological roadmap.

\section{Thinking: Reasoning Before Action Generation}
\label{sec:thinking}

Thinking introduces intermediate computation before low-level action generation to mitigate short-horizon decisions, ambiguous grounding, and error accumulation in long-horizon tasks. Rather than mapping observations and instructions directly to motor commands, these methods construct task plans, spatial targets, trajectories, future states, or dynamics-aware representations that condition the action policy. Existing approaches can be divided into \emph{explicit thinking}, which exposes intermediate reasoning in observable forms, and \emph{implicit thinking}, which performs predictive or planning computation in latent representations. This distinction reflects a central trade-off between interpretability and computational efficiency.

\paragraph{Explicit Thinking.}
Explicit thinking represents intermediate decisions through language, visual, action-level, or multimodal structures. Grounded reasoning methods generate task decompositions, object locations, and robot-state descriptions to connect linguistic planning with embodied control~\cite{zawalski2024robotic,sun-etal-2025-emma}. Visual approaches instead predict future images, optical flow, or trajectory prompts, providing spatially grounded targets and motion cues that language alone may not express precisely~\cite{zhao2025cotvlavisualchainofthoughtreasoning,zhong2025flowvlavisualchainthoughtbased,zheng2025tracevlavisualtraceprompting,wang2026vlathinkerboostingvisionlanguageactionmodels}. As reasoning moves closer to control, action-level methods use intentions or trajectories as intermediate representations, more directly constraining end-effector motion and supporting recovery from execution deviations~\cite{zhong2026acotvlaactionchainofthoughtvisionlanguageaction,li2026tcot}. Multimodal methods further combine language, vision, affordances, and actions through parallel reasoning streams or unified generative models~\cite{li2025coavlaimprovingvisionlanguageactionmodels,zhong2026dualcotvlavisuallinguisticchainthought,wen2025dvladiffusionvisionlanguageactionmodel,yin2026deepthinkvlaenhancingreasoningcapability,qu2026eo1openunifiedembodied}. These observable representations improve supervision and diagnosis, but introduce additional generation latency and may propagate errors from incorrect intermediate predictions.

\paragraph{Implicit Thinking.}
Implicit thinking performs pre-action reasoning without emitting complete language chains, future images, or explicit trajectories. Latent-planning methods compress linguistic or visual plans into compact representations, or allocate additional recurrent computation to refine action features before decoding~\cite{huang2025thinkactvisionlanguageactionreasoningreinforced,huang2026fastthinkactefficientvisionlanguageactionreasoning,tur2026recurrentdepthvlaimplicittesttime,pai2025mimicvideovideoactionmodelsgeneralizable}. World-model approaches learn predictive states that encode future visual observations, geometry, proprioception, or action-conditioned dynamics, enabling the policy to anticipate environmental changes before acting~\cite{liu2026last0latentspatiotemporalchainofthought,ye2026worldactionmodelszeroshot,zhang2025dreamvlavisionlanguageactionmodeldreamed,cen2025worldvlaautoregressiveactionworld,cen2026rynnvla002unifiedvisionlanguageactionworld}. Related video-action models jointly learn temporal visual dynamics and robot actions, while increasingly avoiding expensive pixel-level generation at deployment through latent prediction or representation distillation~\cite{shen2025videovlavideogeneratorsgeneralizable,li2025unifiedvideoactionmodel,yan2026svamshortcutvideoactionmodel,xu2026futurevlajointvisuomotorprediction,yuan2026fastwamworldactionmodels}. Compared with explicit thinking, these methods offer more compact and physically grounded computation, but their internal reasoning is harder to inspect, supervise, and verify.

\section{Inference Steering and Decoding: Controlling Action Generation}
\label{sec:inference_decoding}

Inference Steering and Decoding intervenes in the process that converts encoded observations, instructions, and robot states into executable actions. Its targets include hidden representations, action distributions, logits, token sequences, sampling trajectories, and cached computation. Existing methods follow two complementary directions: \emph{Representation Steering and Contrastive Decoding} improves alignment and controllability by modifying internal states or output distributions, while \emph{Efficient Decoding and Inference Acceleration} reduces the latency and redundancy of action generation. The former primarily addresses whether generated actions are task-aligned, whereas the latter addresses whether they can be produced fast enough for closed-loop control.

\paragraph{Representation Steering and Contrastive Decoding.}
These methods construct deployment-time signals that suppress spurious visual priors, strengthen instruction grounding, or move internal representations away from failure-related states. Action-level contrastive methods compare predictions under original and perturbed visual or language conditions, emphasizing actions that depend on task-relevant evidence while suppressing visually inconsistent or language-insensitive behavior~\cite{wu2026policycontrastivedecodingrobotic,QIU2026132507,yang2025steering,zhan2026stable,choi2026scaleselfuncertaintyconditionedadaptive}. Activation steering instead modifies hidden states using success--failure subspaces, language-sensitive directions, evolutionary search, or sparse autoencoder features~\cite{miao2026contrastiveconceptoractivationsteering,dong2026doeslanguagemattermultilingual,li2026deployingvlafinetuningplugandplay,khan2025controlling,swann2026sparseautoencodersrevealinterpretable}. Compared with full policy retraining, these approaches are often lightweight and modular, but their effectiveness depends on whether the chosen perturbation, residual, or activation direction accurately captures the underlying failure mode.

\paragraph{Efficient Decoding and Inference Acceleration.}
This direction reduces computation across action decoding, consecutive control cycles, and multimodal processing. Parallel and speculative decoding replace serial token generation with iterative refinement or draft-and-verify procedures, while incorporating geometric similarity, kinematic consistency, or execution-stage information to accommodate continuous robot motion~\cite{song2026pdvlaacceleratingvisionlanguageactionmodel,wang2025specvlaspeculativedecodingvisionlanguageaction,zheng2026kervkinematicrectifiedspeculativedecoding,zheng2026heisdhybridspeculativedecoding,lu2026faster}. Temporal reuse exploits similarity between adjacent observations and actions by reusing visual caches or previously generated actions during stable execution phases~\cite{xu2025vlacacheefficientvisionlanguageactionmanipulation,tan2025thinktwiceactonce}. Token and pipeline compression further remove redundant visual tokens, layers, or diffusion computation using interaction-aware and action-aware importance signals~\cite{cheng2026vlaiaptrainingfreevisualtoken,wang2026specprunevlaacceleratingvisionlanguageactionmodels,yang2025efficientvlatrainingfreeaccelerationcompression}. These methods improve deployment efficiency, but aggressive reuse or pruning may remove information required near contact, alignment, or rapid state transitions.

\section{Verification: Reliable Action Selection and Execution Commitment}
\label{sec:verification}

Verification operates after candidate actions are generated and before, or while, they are committed to execution. Rather than treating every policy output as directly executable, it evaluates whether an action is preferable, reliable, and safe enough to execute. Existing methods fall into two directions: \emph{Candidate Verification and Selection}, which compares alternative actions using semantic, value-based, distributional, or outcome-level signals, and \emph{Uncertainty, Safety, and Execution Commitment}, which determines whether execution should proceed, be constrained, shortened, interrupted, or deferred. Together, they transform VLA control from direct generation into a generate--verify--commit process. 

\paragraph{Candidate Verification and Selection.}
These methods retain multiple candidate actions and select among them using additional evidence. VLM-based verifiers assess whether candidate chunks are consistent with the current observation and instruction, including candidates obtained through sampling, perturbation, or language rewriting~\cite{kwok2025robomonkey,kwok2026scaling,zhao2026action}. Value functions, reward models, and relative critics instead rank actions by predicted task progress, state--action value, or pairwise preference~\cite{dai2025rover,nakamoto2024steering,song2025hume,li2026vlaattc}. Other approaches use policy-distribution statistics, simulated outcomes, or logical constraints to evaluate whether an action is well supported, leads to the intended consequence, or satisfies high-level safety requirements~\cite{jang2025verifier,yang2025steering,wu2025you,obi2025safeplan}. These methods improve reliability without necessarily modifying the base policy, but their effectiveness depends on the quality and calibration of the verifier, critic, simulator, or constraint model.

\paragraph{Uncertainty, Safety, and Execution Commitment.}
This direction establishes when and how generated actions should be executed. Confidence and failure-risk methods estimate token-level uncertainty, conformal risk, anomaly scores, representation-based failure signals, or action-distribution entropy to identify unreliable states and critical execution moments~\cite{karli2025ask,chen2026reconvla,zollo2025confidence,huang2026vlaconf,tang2026shifting,gu2026safe,romer2026failure}. Safety layers then translate such signals into intervention, for example by constraining unsafe actions, adapting force and impedance control, modifying distracting observations, or combining VLA outputs with platform-specific planning modules~\cite{hu2025vlsa,zhang2026safevla,zhang2026compliantvla,hancock2025run,mehboob2026dronevla}. Horizon-control methods address action chunks more specifically by estimating how much of a predicted sequence can be executed before re-observation, using attention, trajectory consistency, routing, or entropy-based criteria~\cite{wang2026vla,chen2026dynamic,chen2025nanovla,liang2026adaptive}. Verification therefore governs not only which action is chosen, but also whether it should be executed and how long the system can safely remain open loop.

\section{Adaptation: Scheduling, Recovery, and Online Improvement}
\label{sec:adaptation}

Adaptation modifies a deployed VLA system's subsequent behavior according to task stage, execution state, and environmental feedback. Unlike \textbf{Thinking}, which expands computation before action generation, or \textbf{Verification}, which primarily arbitrates proposed actions, adaptation changes the continuing control process after execution has entered the loop. Existing methods follow two directions: \emph{Execution-Time Fast-Slow Scheduling}, which coordinates reasoning and control across temporal scales, and \emph{Feedback-Driven Closed-Loop Adaptation and Recovery}, which uses execution feedback for correction, replanning, or online improvement.

\paragraph{Execution-Time Fast-Slow Scheduling.}
Scheduling methods separate expensive semantic reasoning from high-frequency action generation. Fixed-frequency systems run slow reasoning and fast control in parallel or at predefined rates, allowing high-level context to guide responsive execution without blocking the control loop~\cite{zou2025asynchronous,chen2025fast,li2026atvla}. Adaptive systems instead change when to reason, act, or incorporate feedback according to task transitions, contact states, or internal signals~\cite{lin2025onetwovla,huang2025motvla,li2026favla}. This improves the balance between semantic capability and real-time responsiveness, but depends on reliable switching signals and coordination between components operating at different frequencies.

\paragraph{Feedback-Driven Closed-Loop Adaptation and Recovery.}
These methods use tactile signals, force feedback, visual progress, critic judgments, world-model predictions, or delayed rewards to alter future behavior. Correction and recovery approaches detect stagnation or failure during execution and respond through action refinement, rollback, control switching, or replanning without necessarily updating the policy~\cite{bi2026vla,dai2026see,yi2026critic,xu2026vlaintheloop}. Feedback-learning methods instead convert deployment outcomes into update signals for auxiliary modules or the policy itself, ranging from lightweight logit correction to online reinforcement learning and experience-conditioned adaptation~\cite{zang2026test,bai2025evolve,jin2026agentic}. Such updates can improve behavior in the target environment, but require reliable feedback, safe exploration, and safeguards against destabilizing previously learned capabilities.

\section{Deployment-State Reuse: Memory, Retrieval, and Skill Accumulation}
\label{sec:deployment_state_reuse}

Deployment-State Reuse extends VLA decision making beyond the current policy call by retaining or retrieving information across steps, episodes, and external resources. Unlike mechanisms that operate within a single execution cycle, it supplies later decisions with observations, trajectories, successful behaviors, failure cases, demonstrations, skills, or knowledge. Existing methods fall into two groups according to the source of reusable state: \emph{Internal Memory Construction and Experience Evolution}, which derives memory from the system's own interaction history, and \emph{External Knowledge, Tool Use, and Skill Reuse}, which draws on resources maintained outside the current deployment process.

\paragraph{Internal Memory Construction and Experience Evolution.}
Internal memory methods preserve information generated during interaction. Context memory stores historical observations, keyframes, spatial maps, task progress, or predicted future states to compensate for partial observability and support long-horizon control~\cite{shi2026memoryvla,shi2026memoryvlatemporalmodelingmemory,lin2025echovla,li2026spatialmemoryoutofvisionmanipulation,lei2026robomemarenacomprehensivechallengingrobotic,sridhar2025memerscalingmemoryrobot}. Experience memory instead extracts reusable patterns from successful and failed trajectories, hidden states, or recovery histories to guide later intervention and adaptation~\cite{liu2025evovlaselfevolvingvisionlanguageactionmodel,li2026somastrategicorchestrationmemoryaugmented,hu2026echocontinuoushierarchicalmemory}. Action memory operates closer to control by retrieving prior action chunks or action-conditioned representations and injecting them as priors or replayable motion segments~\cite{zhao2026retrievethensteeronlinesuccessmemory,kwon2025rtcachetrainingfreeretrievalrealtime}. Such memory can improve continuity and efficiency, but mismatched retrieval may directly propagate outdated or inappropriate behavior.

\paragraph{External Knowledge, Tool Use, and Skill Reuse.}
External reuse methods obtain deployment support from demonstrations, trajectory banks, skill libraries, prompts, adapters, manuals, or knowledge bases. Example retrieval inserts task-relevant demonstrations as in-context evidence for few-shot or cross-task adaptation~\cite{sridhar2025ricladdingincontextadaptability,zhou2025exploringlimitsvisionlanguageactionmanipulations}. Other methods compress prior experience into retrievable prompts, parameter modules, or task-skill memories that temporarily specialize the policy~\cite{li2025mapvlamemoryaugmentedpromptingvisionlanguageaction,si2026vlaprocrosstaskproceduralmemory,wu2026continuallyevolvingskillknowledge}. Trajectory and skill priors more directly guide action sampling or skill composition, whereas knowledge retrieval supports high-level planning through task rules, recipes, or spatial knowledge~\cite{li2026globalpriormeetslocal,zhai2026skillvlatacklingcombinatorialdiversity,fan2025longvlaunleashinglonghorizoncapability,ma2026generalvlageneralizablevisionlanguageactionmodels,khan2025shakevlavisionlanguageactionmodelbasedbimanual}. These approaches broaden the policy's accessible capabilities without storing all knowledge parametrically, but depend on accurate retrieval and effective interfaces between external resources and action generation.

\section{Future Directions}
\label{sec:future_directions}

\subsection{VLA Harness Engineering}
\label{subsec:vla_harness_engineering}

Deployment-time intelligence requires a systematic engineering layer around the policy rather than isolated reasoning, verification, memory, or adaptation modules. A practical VLA harness should standardize multimodal data representations, runtime interfaces for scheduling, action buffering, verification, rollback, and safe fallback, as well as complete execution logging for candidate actions, uncertainty, feedback, memory access, and failure causes. Such infrastructure would make VLA systems modular, monitorable, replayable, and diagnosable, while enabling systematic comparison of deployment-time components under different execution conditions.

\subsection{Toward Self-Evolving VLA Systems}
\label{subsec:self_evolving_vla_systems}

Self-evolving VLA systems should improve from deployment through a closed loop of execution, logging, failure diagnosis, experience filtering, update, validation, and reuse. This evolution may be non-parametric, through growing memories and skill libraries, or parametric, through prompts, adapters, auxiliary modules, or online policy learning. The main challenge is feedback reliability, since failures may arise from perception, grounding, planning, control, or recovery. Effective systems therefore require fine-grained traces, trustworthy progress estimation, causal diagnosis, rollback, and update validation. A practical design will likely combine stable low-level control with verifiers, memory, retrieval, and selectively activated learning modules, balancing adaptation against safety and catastrophic degradation.

Beyond these broader directions, Appendix~\ref{app:open_questions}
examines three more specific questions concerning the composition and
arbitration of deployment-time mechanisms, adaptive allocation of
deployment-time compute, and the evaluation and attribution of system
improvements.

\section{Conclusion}
\label{sec:conclusion}

This survey presents deployment-time intelligence as a unified view of how VLA systems operate beyond a single policy call. We organize the literature into five families: \textbf{Thinking}, \textbf{Inference Steering and Decoding}, \textbf{Verification}, \textbf{Adaptation}, and \textbf{Deployment-State Reuse}. Together, they distinguish a static VLA policy from a deployed agent that can reason, control action generation, assess decisions, respond to feedback, and reuse experience. Future progress will depend not only on stronger policies, but also on reliable, auditable, and adaptive deployment systems.

\section{Limitations}
\label{sec:limitations}

This survey has several limitations. First, the proposed taxonomy is function-oriented and non-exclusive.
Methods spanning multiple deployment-time roles may therefore appear
in more than one category, although they are discussed in detail under
their main technical contribution. Second, the VLA literature is evolving rapidly, and a substantial portion of recent work appears first as preprints, making complete and fully stable coverage difficult. Third, direct quantitative comparison across methods remains challenging because existing studies use different policy backbones, robot platforms, task suites, action representations, and evaluation protocols. We therefore summarize reported improvements when available but avoid unified rankings that may obscure methodological differences. Finally, our scope focuses on mechanisms whose defining function is exercised during inference or deployment. Generic policy pretraining, architecture design, and offline optimization are discussed only when they directly enable deployment-time behavior. These choices make the survey more focused, but may omit broader training-side advances that also affect deployment performance.

\bibliography{custom}

\appendix

\section{Survey Scope and Taxonomy Construction}
\label{app:survey_scope}

\subsection{Related Surveys and Scope Distinction}
\label{app:related_surveys}

Existing surveys have established a broad understanding of
Vision-Language-Action models, but most organize the literature around
the construction, training, or evaluation of the underlying policy.
General VLA surveys examine model components, policy architectures,
control strategies, task planning, training data, optimization methods,
benchmarks, simulation platforms, real-world applications, and open
challenges~\citep{Ma_2026,li2025surveyvisionlanguageactionmodelsembodied,sapkota2026visionlanguageactionvlamodelsconcepts,din2025visionlanguageactionmodels}.
Other broad reviews emphasize pure VLA modeling paradigms, real-world
robotic deployment, modular system design, or large-VLM-based
manipulation policies~\citep{zhang2025purevisionlanguageaction,Kawaharazuka_2025,xu2025anatomyvisionlanguageactionmodelsmodules,shao2025largevlmbasedvisionlanguageactionmodels}.
Collectively, these surveys explain how VLA policies are designed,
trained, transferred, and evaluated. Deployment-related issues are
typically treated as one component of a broader taxonomy, an evaluation
setting, or a future challenge rather than the primary organizing axis.

A complementary group of surveys focuses on individual dimensions of
the VLA pipeline. Action-token surveys categorize VLA models according
to the representations connecting multimodal understanding with
executable control~\citep{zhong2025surveyvisionlanguageactionmodelsaction}.
Efficiency surveys examine model architecture, perceptual processing,
action generation, compression, and training- or inference-time
acceleration~\citep{guan2025efficientvisionlanguageactionmodelsembodied,yu2026surveyefficientvisionlanguageactionmodels}.
Data-centric work organizes the field around datasets, benchmarks, and
data engines~\citep{wang2026visionlanguageactionroboticssurveydatasets},
while safety surveys analyze threats, defenses, evaluation procedures,
and deployment risks~\citep{li2026visionlanguageactionsafetythreatschallenges}.
World-model surveys focus on predictive representations of physical
dynamics and their integration with action generation~\citep{wang2026worldactionmodelsfrontier,li2025comprehensivesurveyworldmodels}.
Although these reviews cover selected inference- or deployment-time
techniques, each remains centered on a particular policy component,
system property, or research objective.

Related perspectives have also emerged in the broader language and
vision-language literature. Existing surveys study test-time adaptation,
test-time scaling, inference-time algorithms, verification, and
inference-time self-improvement~\citep{xiao2024modeladaptationtesttime,Liang_2024,zhang2025surveytesttimescalinglarge,welleck2024decodingmetagenerationinferencetimealgorithms,dong2024surveyllminferencetimeselfimprovement,venktesh2025trustverifysurveyverification,dong2025adaptingvisionlanguagemodelslabels}.
These studies provide useful conceptual precedents for extending a
fixed model after training. VLA deployment, however, introduces a
distinct closed-loop structure: model outputs become physical actions,
actions modify the environment, and the resulting observations and
feedback condition subsequent decisions. Consequently, deployment-time
interventions must account for temporal coupling, physical feasibility,
execution safety, feedback delay, and error propagation across control
steps.

Our survey is complementary to both general VLA reviews and
dimension-specific surveys. We use the \emph{deployed VLA agent}, rather
than the policy architecture, training pipeline, dataset, or action
representation, as the primary unit of analysis. A method is included
when its defining capability remains active or is invoked after a VLA
policy enters inference or physical execution. This criterion does not
require the method to be training-free. A deployment-time capability
may rely on pretraining, supervised fine-tuning, reinforcement learning,
calibration, or auxiliary-module fitting, provided that the resulting
mechanism remains operational during deployment.

Accordingly, we organize the literature by its intervention
point along the closed-loop execution timeline:
\textbf{Thinking} before action generation,
\textbf{Inference Steering and Decoding} during action generation,
\textbf{Verification} before or during execution commitment,
\textbf{Adaptation} in response to task states and execution feedback,
and \textbf{Deployment-State Reuse} across steps, execution cycles, or
episodes. Generic backbone pretraining, data scaling, architecture
design, and ordinary offline policy optimization fall outside our
central scope unless they explicitly instantiate a mechanism that
continues to participate in deployed decision making.
Table~\ref{tab:related_vla_surveys} summarizes this distinction.

\subsection{Taxonomy Assignment and Boundary Cases}
\label{app:taxonomy_assignment}

Our taxonomy is function-oriented and non-exclusive. We categorize a
method according to the deployment-time functions that remain active
during inference or closed-loop execution, rather than according to its
backbone architecture, training objective, or the terminology adopted
by the original paper. A method may therefore appear in multiple
categories when it implements multiple substantive deployment-time
mechanisms. For example, a system may construct an explicit plan before
action generation, invoke a verifier before execution, and update a
memory after receiving feedback. Assigning such a system exclusively to
one family would obscure important interactions among its components.
Accordingly, the full taxonomy and chronological roadmap permit
cross-category listings. To avoid unnecessary repetition, however, each
method is discussed in detail only once, under the category that best
captures its main technical contribution, while its additional roles
may be indicated through cross-listing in the figures or method index.

For aggregate statistics, we distinguish between unique-paper counts
and family-level counts. Each publication is counted once when reporting
the total number of reviewed papers. In family-level temporal
statistics, a publication contributes at most one count to each family
in which it implements a substantive mechanism. Consequently, the sum
of family-level counts may exceed the number of unique publications.
Minor implementation details are not sufficient for cross-listing. An
additional category is assigned only when the corresponding mechanism
has an explicit runtime function, affects deployed decision making, and
is technically described or empirically evaluated in the original
work.

Several boundaries require particular clarification.
\textbf{Thinking} constructs an intermediate reasoning, planning, or
predictive state before final action generation, whereas
\textbf{Inference Steering and Decoding} directly modifies the
representations, distributions, sampling process, or computation used
to generate actions.
\textbf{Verification} evaluates currently proposed actions or controls
their execution commitment, whereas \textbf{Adaptation} changes the
subsequent control process in response to task state or execution
feedback.
Short-lived reuse of cached features, decoding states, or immediately
preceding actions is categorized as efficient decoding, while
\textbf{Deployment-State Reuse} requires information to be retained or
retrieved as reusable state across steps, execution cycles, tasks, or
episodes.
Within Deployment-State Reuse, internal memory is derived from the
agent's own interaction history, whereas external reuse draws on
demonstrations, skills, prompts, parameter modules, tools, or knowledge
resources maintained outside the current deployment trajectory.

We include both end-to-end VLA methods and VLA-centered agent systems
when a VLA policy remains a central action-generating component and the
reviewed mechanism directly participates in robotic inference or
execution. Adjacent language-model or vision-language-model methods are
included only when they are explicitly integrated with, evaluated for,
or formulated as a deployment mechanism for VLA-based embodied control.
Generic reasoning, planning, retrieval, or memory methods without a
clear VLA execution interface are outside the central scope of this
survey. These rules preserve the functional coverage of multi-stage
systems while preventing the taxonomy from expanding into a general
survey of embodied agents.


\providecommand{\surveyYes}{\(\checkmark\)}
\providecommand{\surveyPart}{\(\circ\)}
\providecommand{\surveyNo}{--}

\begin{table*}[t]
\centering
\footnotesize
\setlength{\tabcolsep}{4.5pt}
\renewcommand{\arraystretch}{1.13}

\caption{
Comparison with representative VLA surveys.
\surveyYes~denotes systematic or primary coverage,
\surveyPart~denotes partial coverage, and
\surveyNo~denotes that the dimension is not a central organizing axis.
}
\label{tab:related_vla_surveys}

\begin{tabularx}{
    \textwidth
}{
    @{}
    >{\raggedright\arraybackslash}p{3.0cm}
    >{\raggedright\arraybackslash}X
    >{\centering\arraybackslash}p{2.0cm}
    >{\centering\arraybackslash}p{2.0cm}
    >{\centering\arraybackslash}p{2.0cm}
    @{}
}
\toprule

\textbf{Survey}
&
\textbf{Primary Organizing Axis}
&
\shortstack{\textbf{Policy / Data}\\\textbf{Design}}
&
\shortstack{\textbf{Runtime}\\\textbf{Mechanisms}}
&
\shortstack{\textbf{Closed-Loop}\\\textbf{Timeline}}
\\

\midrule
\multicolumn{5}{@{}l}{\textit{General VLA surveys}}\\
\addlinespace[1pt]

\citet{Ma_2026}
&
Model components, low-level control policies, and high-level task
planning
&
\surveyYes
&
\surveyPart
&
\surveyNo
\\

\citet{li2025surveyvisionlanguageactionmodelsembodied}
&
Architectures, datasets, pre-training, post-training, and evaluation
&
\surveyYes
&
\surveyPart
&
\surveyNo
\\

\citet{sapkota2026visionlanguageactionvlamodelsconcepts}
&
Concepts, architectural progress, applications, and challenges
&
\surveyYes
&
\surveyPart
&
\surveyNo
\\

\citet{din2025visionlanguageactionmodels}
&
VLA models, robotic datasets, and simulation platforms
&
\surveyYes
&
\surveyPart
&
\surveyNo
\\

\citet{zhang2025purevisionlanguageaction}
&
VLA modeling paradigms, datasets, benchmarks, and simulators
&
\surveyYes
&
\surveyPart
&
\surveyNo
\\

\citet{Kawaharazuka_2025}
&
Architectures, training, datasets, and real-world applications
&
\surveyYes
&
\surveyPart
&
\surveyNo
\\

\midrule
\multicolumn{5}{@{}l}{\textit{Dimension-specific VLA surveys}}\\
\addlinespace[1pt]

\citet{zhong2025surveyvisionlanguageactionmodelsaction}
&
Action-token formulation and representation
&
\surveyYes
&
\surveyNo
&
\surveyNo
\\

\citet{guan2025efficientvisionlanguageactionmodelsembodied}
&
Efficiency across architecture, perception, action generation, and
inference
&
\surveyPart
&
\surveyPart
&
\surveyNo
\\

\citet{wang2026visionlanguageactionroboticssurveydatasets}
&
Datasets, benchmarks, and data engines
&
\surveyYes
&
\surveyNo
&
\surveyNo
\\

\citet{li2026visionlanguageactionsafetythreatschallenges}
&
Training- and inference-time threats, defenses, evaluation, and
deployment
&
\surveyPart
&
\surveyPart
&
\surveyNo
\\

\citet{wang2026worldactionmodelsfrontier}
&
Predictive world modeling and action generation
&
\surveyYes
&
\surveyPart
&
\surveyNo
\\

\midrule

\textbf{Ours}
&
\textbf{Deployment-time interventions across the closed-loop execution
timeline}
&
\surveyNo
&
\surveyYes
&
\surveyYes
\\

\bottomrule
\end{tabularx}

\vspace{-2mm}
\end{table*}

\subsection{Literature Collection and Inclusion Criteria}
\label{app:literature_collection}

We conducted a structured literature search through arXiv and Google
Scholar, complemented by backward and forward citation tracing from
representative VLA papers and existing surveys. The search combined
\emph{vision-language-action} and \emph{VLA} with terms describing
deployment-time mechanisms, including \emph{reasoning},
\emph{test-time inference}, \emph{steering}, \emph{decoding},
\emph{verification}, \emph{uncertainty}, \emph{safety},
\emph{adaptation}, \emph{feedback}, \emph{memory},
\emph{retrieval}, and \emph{online learning}. Because recent methods
do not consistently use a shared term for deployment-time
intelligence, we additionally traced references, citing papers, and
related work from initially identified studies.

A publication was included when it satisfied three criteria:
(1) it studied a VLA policy or a VLA-centered embodied system;
(2) its defining mechanism remained active or was invoked during
inference, closed-loop execution, or cross-step and cross-episode
state reuse; and (3) it provided sufficient technical or empirical
detail to determine the mechanism's role in the deployment process.
We excluded generic backbone pretraining, data scaling, architecture
design, and ordinary offline policy optimization when they did not
instantiate a distinct deployment-time mechanism. We also excluded
general LLM- or VLM-based planning, memory, and retrieval methods
without a clear interface to VLA-based robotic control. When multiple
versions of the same work were available, the preprint and archival
publication were merged as one work, and the most recent version was
used for analysis.

Based on these criteria, we included \textbf{107} distinct VLA-related studies in the survey. These studies are organized into five families: 27 on Thinking, 20 on Inference Steering and Decoding, 27 on Verification, 13 on Adaptation, and 21 on Deployment-State Reuse. Since our taxonomy allows non-exclusive assignment, individual studies may contribute to multiple families. Accordingly, the five families contain 108 category-level entries in total, with TACO being cross-listed under both Inference Steering and Decoding and Verification.

The literature search and all quantitative analyses were finalized on
June 30, 2026. Accordingly, the publication counts and temporal trends
in Figures~\ref{fig:deployment_time_overview}
and~\ref{fig:deployment-time-vla-timeline} include only works publicly
available by this date. A small number of later studies may be cited
in the qualitative discussion when they directly support an open
question or emerging direction, but they are excluded from the
taxonomy statistics and chronological counts. Category assignment
follows the non-exclusive rules described in
Appendix~\ref{app:taxonomy_assignment}.

\section{Extended Taxonomy and Method Details}
\label{app:extended_taxonomy}

\subsection{Full Taxonomy and Chronological Roadmap}
\label{app:full_taxonomy}

\begin{figure*}[t]
    \centering
    \includegraphics[width=\textwidth]{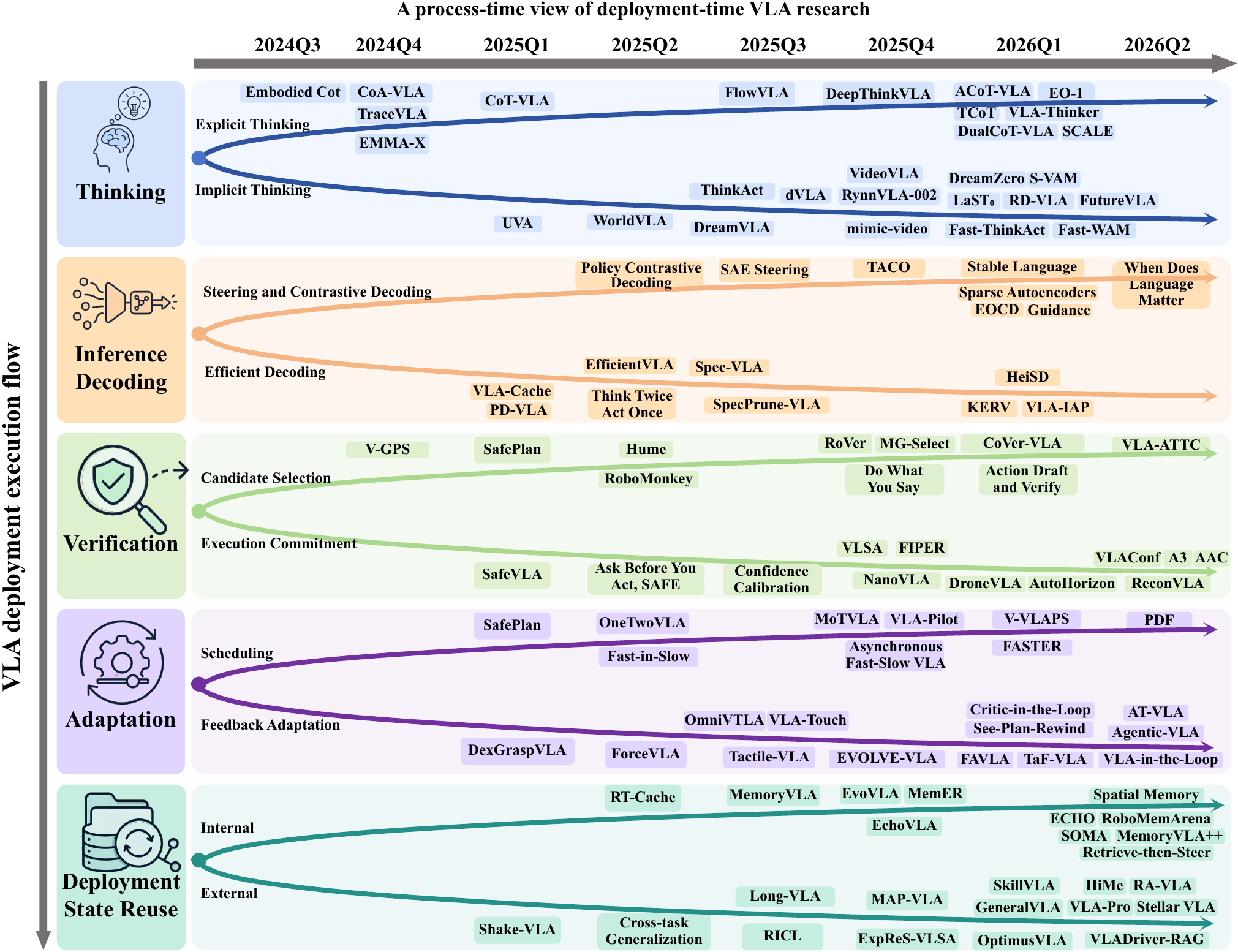}
    \caption{
    Chronological roadmap of deployment-time intelligence for VLA models.
    Representative methods are arranged by publication quarter and
    deployment-time role. Methods spanning multiple roles may appear in
    more than one category.
    }
    \label{fig:deployment-time-vla-timeline}
    \vspace{-2mm}
\end{figure*}

Figures~\ref{fig:deployment-time-vla-taxonomy} and~\ref{fig:deployment-time-vla-timeline} provide complementary views of the reviewed literature. The full taxonomy expands the compact taxonomy in the main paper into fine-grained mechanism groups and representative methods. It preserves the five execution-time families while exposing the internal distinctions that are omitted from the shortened main-text discussion. The chronological roadmap instead organizes representative work by publication quarter and category, making it possible to inspect when different deployment-time capabilities emerged and how the research emphasis broadened over time. The taxonomy should therefore be read as a structural view of the design space, while the roadmap provides a temporal view of the same literature.

The two figures also clarify that the five families are not mutually isolated modules. Thinking, Inference Steering and Decoding, Verification, and Adaptation correspond to successive intervention points within a closed-loop execution cycle. Deployment-State Reuse operates across a longer horizon and may provide memories, demonstrations, skills, or knowledge to any of the preceding stages. Individual systems may consequently span several branches of the
taxonomy. We discuss each work primarily under its main technical
contribution while retaining cross-listings for other substantive
deployment-time roles.


\definecolor{hiddendraw}{RGB}{0,0,0}
\newcommand{\papercite}[3]{#1~\cite{#2}#3}

\definecolor{coral}{RGB}{255, 127, 80}
\definecolor{sage}{RGB}{128, 177, 133}
\definecolor{azure}{RGB}{91, 155, 213}
\definecolor{lilac}{RGB}{180, 160, 207}
\definecolor{tealgray}{RGB}{102, 153, 153}
\definecolor{orangegray}{RGB}{230, 145, 56}
\definecolor{rootgray}{RGB}{130, 130, 130}

\begin{figure*}[!htbp]
\vspace{-2em}
\centering
\begin{forest}
    forked edges,
    for tree={
        grow=east,
        reversed=true,
        anchor=base west,
        parent anchor=east,
        child anchor=west,
        base=left,
        font=\footnotesize,
        rectangle,
        draw,
        rounded corners,
        align=left,
        minimum width=2.5em,
        minimum height=1.2em,
        edge+={darkgray, line width=0.6pt},
        s sep=6pt,
        l sep=10pt,
        inner xsep=3pt,
        inner ysep=1pt,
        ver/.style={rotate=90, child anchor=north, parent anchor=south, anchor=center},
    },
    where level=1{font=\scriptsize}{},
    where level=2{font=\scriptsize}{},
    where level=3{font=\scriptsize}{},
    where level=4{font=\scriptsize}{},
    where level=5{font=\scriptsize}{},
    [{Deployment-Time\\VLA Agents}, draw=rootgray, color=rootgray!100, fill=rootgray!15, thick, text=black, ver, align=center
        [Thinking, color=azure, fill=azure!15, thick, text=black
            [Explicit\\Thinking, color=azure, fill=azure!15
                [Grounded CoT, color=azure, fill=azure!10
                    [
                        \papercite{Embodied Reasoning}{zawalski2024robotic}{,}
                        \papercite{EMMA-X}{sun-etal-2025-emma}{}
                    ]
                ]
                [Visual Goals, color=azure, fill=azure!10
                    [
                        \papercite{CoT-VLA}{zhao2025cotvlavisualchainofthoughtreasoning}{,}
                         \papercite{DeepThinkVLA}{yin2026deepthinkvlaenhancingreasoningcapability}{,}
                        \papercite{FlowVLA}{zhong2025flowvlavisualchainthoughtbased}{,}\\
                        \papercite{TraceVLA}{zheng2025tracevlavisualtraceprompting}{,}
                        \papercite{VLA-Thinker}{wang2026vlathinkerboostingvisionlanguageactionmodels}{}
                    ]
                ]
                [Action-level Planning, color=azure, fill=azure!10
                    [
                        \papercite{ACoT-VLA}{zhong2026acotvlaactionchainofthoughtvisionlanguageaction}{,}
                        \papercite{TCoT}{li2026tcot}{}
                    ]
                ]
                [Multimodal Thought, color=azure, fill=azure!10
                    [
                        \papercite{CoA-VLA}{li2025coavlaimprovingvisionlanguageactionmodels}{,}
                        \papercite{DualCoT-VLA}{zhong2026dualcotvlavisuallinguisticchainthought}{,}
                        \papercite{dVLA}{wen2025dvladiffusionvisionlanguageactionmodel}{,}\\
                        \papercite{EO-1}{qu2026eo1openunifiedembodied}{}
                    ]
                ]
            ]
            [Implicit\\Thinking, color=azure, fill=azure!15
                [Latent Plans, color=azure, fill=azure!10
                    [
                        \papercite{ThinkAct}{huang2025thinkactvisionlanguageactionreasoningreinforced}{,}
                        \papercite{Fast-ThinkAct}{huang2026fastthinkactefficientvisionlanguageactionreasoning}{}{,}
                        \papercite{RD-VLA}{tur2026recurrentdepthvlaimplicittesttime}{}
                    ]
                ]
                [World Models, color=azure, fill=azure!10
                    [
                        \papercite{LaST$_0$}{liu2026last0latentspatiotemporalchainofthought}{,}
                        \papercite{DreamZero}{ye2026worldactionmodelszeroshot}{,}
                        \papercite{DreamVLA}{zhang2025dreamvlavisionlanguageactionmodeldreamed}{,}
                        \papercite{WorldVLA\\}{cen2025worldvlaautoregressiveactionworld}{,}
                        \papercite{RynnVLA-002}{cen2026rynnvla002unifiedvisionlanguageactionworld}{}
                    ]
                ]
                [Video-Action, color=azure, fill=azure!10
                    [
                        \papercite{VideoVLA}{shen2025videovlavideogeneratorsgeneralizable}{,}
                        \papercite{UVA}{li2025unifiedvideoactionmodel}{,}
                        \papercite{mimic-video}{pai2025mimicvideovideoactionmodelsgeneralizable}{,}
                        \papercite{S-VAM\\}{yan2026svamshortcutvideoactionmodel}{,}
                        \papercite{FutureVLA}{xu2026futurevlajointvisuomotorprediction}{,}
                        \papercite{Fast-WAM}{yuan2026fastwamworldactionmodels}{}
                    ]
                ]
            ]
        ]
        [Inference Steering\\and Decoding, color=orangegray, fill=orangegray!15, thick, text=black
            [Steering and\\Contrastive Decoding, color=orangegray, fill=orangegray!15
                [Action Contrast, color=orangegray, fill=orangegray!10
                    [
                        \papercite{PCD}{wu2026policycontrastivedecodingrobotic}{,}
                        \papercite{EOCD}{QIU2026132507}{,}
                        \papercite{TACO}{yang2025steering}{,}\\
                        \papercite{Stable Language Guidance}{zhan2026stable}{,}
                        \papercite{SCALE}{choi2026scaleselfuncertaintyconditionedadaptive}{}
                    ]
                ]
                [Activation Steering, color=orangegray, fill=orangegray!10
                    [
                        \papercite{COAST}{miao2026contrastiveconceptoractivationsteering}{,}
                        \papercite{Step-wise Language Sensitivity}{dong2026doeslanguagemattermultilingual}{,}\\
                        \papercite{VLA-Pilot}{li2026deployingvlafinetuningplugandplay}{,}
                        \papercite{SAE Steering}{khan2025controlling}{,}\\
                        \papercite{Sparse Autoencoders}{swann2026sparseautoencodersrevealinterpretable}{}
                    ]
                ]
            ]
            [Efficient\\Decoding, color=orangegray, fill=orangegray!15
                [Action Decoding, color=orangegray, fill=orangegray!10
                    [
                        \papercite{PD-VLA}{song2026pdvlaacceleratingvisionlanguageactionmodel}{,}
                        \papercite{Spec-VLA}{wang2025specvlaspeculativedecodingvisionlanguageaction}{,}
                        \papercite{KERV\\}{zheng2026kervkinematicrectifiedspeculativedecoding}{,}
                        \papercite{HeiSD}{zheng2026heisdhybridspeculativedecoding}{,}\\
                        \papercite{FASTER}{lu2026faster}{}
                    ]
                ]
                [Temporal Reuse, color=orangegray, fill=orangegray!10
                    [
                        \papercite{VLA-Cache}{xu2025vlacacheefficientvisionlanguageactionmanipulation}{,}
                        \papercite{FlashVLA}{tan2025thinktwiceactonce}{}
                    ]
                ]
                [Token Compression, color=orangegray, fill=orangegray!10
                    [
                        \papercite{VLA-IAP}{cheng2026vlaiaptrainingfreevisualtoken}{,}
                        \papercite{SpecPrune-VLA}{wang2026specprunevlaacceleratingvisionlanguageactionmodels}{,}\\
                        \papercite{EfficientVLA}{yang2025efficientvlatrainingfreeaccelerationcompression}{}
                    ]
                ]
            ]
        ]
        [Verification, color=sage, fill=sage!15, thick, text=black
            [Candidate\\Selection, color=sage, fill=sage!15
                [VLM Verifiers, color=sage, fill=sage!10
                    [
                        \papercite{RoboMonkey}{kwok2025robomonkey}{,}
                        \papercite{CoVer-VLA}{kwok2026scaling}{,}
                        \papercite{Action Draft and Verify}{zhao2026action}{}
                    ]
                ]
                [Value Critics, color=sage, fill=sage!10
                    [
                        \papercite{RoVer}{dai2025rover}{,}
                        \papercite{V-GPS}{nakamoto2024steering}{,}
                        \papercite{Hume}{song2025hume}{,}
                        \papercite{VLA-ATTC}{li2026vlaattc}{}
                    ]
                ]
                [Outcome Logic, color=sage, fill=sage!10
                    [
                        \papercite{Do What You Say}{wu2025you}{,}
                        \papercite{SafePlan}{obi2025safeplan}{,}
                        \papercite{MG-Select}{jang2025verifier}{}
                    ]
                ]
            ]
            [Execution\\Commitment, color=sage, fill=sage!15
                [Confidence, color=sage, fill=sage!10
                    [
                        \papercite{Ask Before You Act}{karli2025ask}{,}
                        \papercite{ReconVLA}{chen2026reconvla}{,}\\
                        \papercite{Confidence Calibration}{zollo2025confidence}{,}
                        \papercite{VLAConf}{huang2026vlaconf}{}
                    ]
                ]
                [Failure Risk, color=sage, fill=sage!10
                    [
                        \papercite{SAFE}{gu2026safe}{,}
                        \papercite{Critical Uncertainty}{tang2026shifting}{,}
                        \papercite{FIPER}{romer2026failure}{}
                    ]
                ]
                [Safety Layers, color=sage, fill=sage!10
                    [
                        \papercite{VLSA}{hu2025vlsa}{,}
                        \papercite{SafeVLA}{zhang2026safevla}{,}
                        \papercite{CompliantVLA-adaptor\\}{zhang2026compliantvla}{,}
                        \papercite{BYOVLA}{hancock2025run}{,}
                        \papercite{DroneVLA}{mehboob2026dronevla}{}
                    ]
                ]
                [Horizon Control, color=sage, fill=sage!10
                    [
                        \papercite{AutoHorizon}{wang2026vla}{,}
                        \papercite{A3}{chen2026dynamic}{,}
                        \papercite{NanoVLA}{chen2025nanovla}{,}\\
                        \papercite{AAC}{liang2026adaptive}{}
                    ]
                ]
            ]
        ]
        [Adaptation, color=lilac, fill=lilac!15, thick, text=black
        [Scheduling, color=lilac, fill=lilac!15
            [Fixed Switching, color=lilac, fill=lilac!10
                [
                    \papercite{Asynchronous Fast-Slow VLA}{zou2025asynchronous}{,}
                    \papercite{Fast-in-Slow}{chen2025fast}{,}
                    \papercite{AT-VLA}{li2026atvla}{}
                ]
            ]
            [Adaptive Switching, color=lilac, fill=lilac!10
                [
                    \papercite{OneTwoVLA}{lin2025onetwovla}{,}
                    \papercite{MoTVLA}{huang2025motvla}{,}
                    \papercite{FAVLA}{li2026favla}{}
                ]
            ]
        ]
        [Feedback\\Adaptation, color=lilac, fill=lilac!15
            [Feedback Recovery, color=lilac, fill=lilac!10
                [
                    \papercite{ForceVLA}{yu2026forcevla}{,}
                    \papercite{Tactile-VLA}{huang2025tactile}{,}
                    \papercite{TaF-VLA}{huang2026tactile}{,}\\
                    \papercite{OmniVTLA}{cheng2025omnivtla}{,}
                    \papercite{VLA-Touch}{bi2026vla}{,}
                    \papercite{See-Plan-Rewind}{dai2026see}{,}\\
                    \papercite{Critic-in-the-Loop}{yi2026critic}{,}
                    \papercite{DexGraspVLA}{zhong2026dexgraspvla}{,}\\
                    \papercite{VLA-in-the-Loop}{xu2026vlaintheloop}{}
                ]
            ]
            [Feedback Learning, color=lilac, fill=lilac!10
                [
                    \papercite{PDF}{zang2026test}{,}
                    \papercite{EVOLVE-VLA}{bai2025evolve}{,}
                    \papercite{Agentic-VLA}{jin2026agentic}{}
                ]
            ]
        ]
    ]
    [Deployment-State\\Reuse, color=tealgray, fill=tealgray!15, thick, text=black
        [Internal, color=tealgray, fill=tealgray!15
            [Context Memory, color=tealgray, fill=tealgray!10
                [
                    \papercite{MemoryVLA}{shi2026memoryvla}{,}
                    \papercite{MemoryVLA++}{shi2026memoryvlatemporalmodelingmemory}{,}\\
                    \papercite{EchoVLA}{lin2025echovla}{,}
                    \papercite{Spatial Memory}{li2026spatialmemoryoutofvisionmanipulation}{,}\\
                    \papercite{PrediMem}{lei2026robomemarenacomprehensivechallengingrobotic}{,}
                    \papercite{MemER}{sridhar2025memerscalingmemoryrobot}{}
                ]
            ]
            [Experience Memory, color=tealgray, fill=tealgray!10
                [
                    \papercite{EvoVLA}{liu2025evovlaselfevolvingvisionlanguageactionmodel}{,}
                    \papercite{SOMA}{li2026somastrategicorchestrationmemoryaugmented}{,}
                    \papercite{ECHO}{hu2026echocontinuoushierarchicalmemory}{}
                ]
            ]
            [Action Memory, color=tealgray, fill=tealgray!10
                [
                    \papercite{Retrieve-then-Steer}{zhao2026retrievethensteeronlinesuccessmemory}{,}
                    \papercite{RT-Cache}{kwon2025rtcachetrainingfreeretrievalrealtime}{}
                ]
            ]
        ]
        [External, color=tealgray, fill=tealgray!15
            [Example Retrieval, color=tealgray, fill=tealgray!10
                [
                    \papercite{RICL}{sridhar2025ricladdingincontextadaptability}{,}
                    \papercite{Cross-task Generalization}{zhou2025exploringlimitsvisionlanguageactionmanipulations}{}
                ]
            ]
            [Prompt-Parameter, color=tealgray, fill=tealgray!10
                [
                    \papercite{MAP-VLA}{li2025mapvlamemoryaugmentedpromptingvisionlanguageaction}{,}
                    \papercite{VLA-Pro}{si2026vlaprocrosstaskproceduralmemory}{,}
                    \papercite{Stellar VLA}{wu2026continuallyevolvingskillknowledge}{}
                ]
            ]
            [Trajectory-Skill, color=tealgray, fill=tealgray!10
                [
                    \papercite{OptimusVLA}{li2026globalpriormeetslocal}{,}
                    \papercite{SkillVLA}{zhai2026skillvlatacklingcombinatorialdiversity}{,}
                    \papercite{Long-VLA}{fan2025longvlaunleashinglonghorizoncapability}{}
                ]
            ]
            [Knowledge RAG, color=tealgray, fill=tealgray!10
                [
                    \papercite{GeneralVLA}{ma2026generalvlageneralizablevisionlanguageactionmodels}{,}
                    \papercite{Shake-VLA}{khan2025shakevlavisionlanguageactionmodelbasedbimanual}{}
                ]
            ]
        ]
    ]
    ]
 \end{forest}
\caption{
Full taxonomy of deployment-time intelligence for VLA models.
Representative methods are grouped by their major deployment-time
roles, and methods spanning multiple roles may appear in more than one
branch.
}
\label{fig:deployment-time-vla-taxonomy}
\vspace{-1em}
\end{figure*}
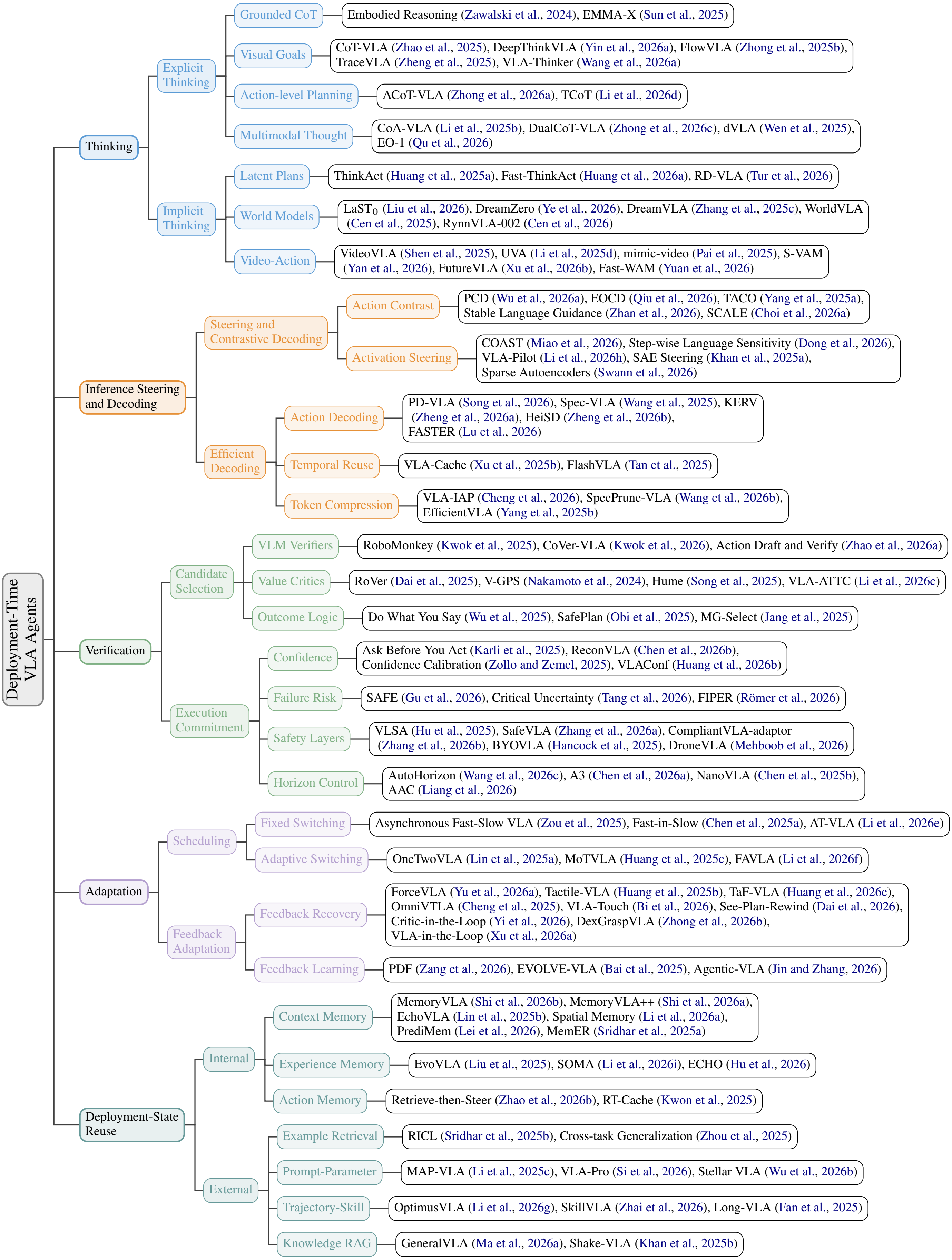

\subsection{Thinking}
\label{app:thinking_details}

Thinking covers deployment-time mechanisms that expand computation before the final action is generated. Instead of mapping the current observation and instruction directly to motor commands, these methods first construct an intermediate representation of task structure, spatial targets, action intent, future states, or physical dynamics. The main distinction is whether this intermediate computation is externally observable. Explicit Thinking exposes language, visual, trajectory, affordance, or multimodal representations, whereas Implicit Thinking performs planning and prediction through latent states, recurrent refinement, world models, or video-action representations. Table~\ref{tab:thinking_summary} provides the method-level comparison.


\subsubsection{Explicit Thinking}
\label{app:explicit_thinking}

\paragraph{Grounded reasoning.}
Grounded reasoning extends chain-of-thought into embodied control by tying intermediate language to objects, task states, and robot configurations. ECoT produces plans, subtasks, target locations, and end-effector states before action prediction, while EMMA-X combines task decomposition with gripper-position guidance and look-ahead spatial reasoning~\citep{zawalski2024robotic,sun-etal-2025-emma}. These methods make the reasoning process easier to supervise and diagnose, but their effectiveness depends on whether linguistic decompositions remain aligned with the geometry and embodiment of the current task.

\paragraph{Visual goals.}
Visual-goal methods use image-space or motion-space predictions as the carrier of pre-action reasoning. CoT-VLA predicts future frames as subgoals, FlowVLA models the transition through optical flow, and TraceVLA overlays historical state-action traces as visual prompts. VLA-Thinker further treats visual reasoning as a callable process that can be invoked when additional perceptual evidence is needed~\citep{zhao2025cotvlavisualchainofthoughtreasoning,zhong2025flowvlavisualchainthoughtbased,zheng2025tracevlavisualtraceprompting,wang2026vlathinkerboostingvisionlanguageactionmodels}. Compared with purely linguistic plans, visual goals preserve spatial structure more directly, although pixel-level prediction can introduce additional computation and irrelevant visual detail.

\begin{table*}[!htbp]
\centering
\scriptsize
\setlength{\tabcolsep}{3.2pt}
\renewcommand{\arraystretch}{1.13}
\caption{Taxonomy-oriented summary of \textit{Thinking} papers reviewed in this section. ``Extra Training'' reports the additional training used to obtain the reasoning capability.}
\label{tab:thinking_summary}
\begin{adjustbox}{width=\textwidth}
\begin{tabular}{p{3.9cm} p{1.45cm} p{1.50cm} p{1.0cm} p{1.2cm} p{4.5cm}}
\toprule
\textbf{Method} & \textbf{Backbone} & \textbf{Extra Training} & \textbf{Aux. Module} & \textbf{Thought Form} & \textbf{Evaluation} \\
\midrule

\rowcolor[gray]{0.92}
\multicolumn{6}{l}{\textbf{Explicit Thinking: Grounded Reasoning}} \\
\midrule
ECoT~\cite{zawalski2024robotic}
& OpenVLA
& SFT
& \noaux
& Language
& \makecell[l]{Real: WidowX generalization tasks} \\

EMMA-X~\cite{sun-etal-2025-emma}
& OpenVLA
& SFT
& \makecell[l]{OWLv2\\SAM}
& Language
& \makecell[l]{Real: WidowX} \\
\midrule

\rowcolor[gray]{0.92}
\multicolumn{6}{l}{\textbf{Explicit Thinking: Visual Goals}} \\
\midrule
CoT-VLA~\cite{zhao2025cotvlavisualchainofthoughtreasoning}
& VILA-U-7B
& PT + SFT
& \noaux
& Image
& \makecell[l]{Sim: LIBERO\\Real: Franka tasks} \\

FlowVLA~\cite{zhong2025flowvlavisualchainthoughtbased}
& \makecell[l]{Emu3\\UniVLA}
& PT + SFT
& \noaux
& \makecell[l]{Image\\Flow}
& \makecell[l]{Sim: LIBERO, SimplerEnv\\Real: AgileX Cobot} \\

TraceVLA~\cite{zheng2025tracevlavisualtraceprompting}
& \makecell[l]{OpenVLA\\Phi3-Vision}
& PT + SFT
& Co-Tracker
& Image
& \makecell[l]{Sim: SimplerEnv\\Real: WidowX} \\

VLA-Thinker~\cite{wang2026vlathinkerboostingvisionlanguageactionmodels}
& OpenVLA-OFT
& SFT + RL
& ZOOM-IN
& \makecell[l]{Image\\Language}
& \makecell[l]{Sim: LIBERO, RoboTwin 2.0} \\

\rowcolor[gray]{0.92}
\multicolumn{6}{l}{\textbf{Explicit Thinking: Action-Level Planning}} \\
\midrule
ACoT-VLA~\cite{zhong2026acotvlaactionchainofthoughtvisionlanguageaction}
& $\pi_{0.5}$
& SFT
& \noaux
& Action
& \makecell[l]{Sim: LIBERO, LIBERO-Plus, VLABench\\Real: AgiBot G1, AgileX tasks} \\

TCoT~\cite{li2026tcot}
& OpenVLA
& ST
& \noaux
& Trajectory
& \makecell[l]{Sim: LIBERO\\Real: AIRBOT} \\
\midrule

\rowcolor[gray]{0.92}
\multicolumn{6}{l}{\textbf{Explicit Thinking: Multimodal Thought}} \\
\midrule
CoA-VLA~\cite{li2025coavlaimprovingvisionlanguageactionmodels}
& Qwen2-VL
& PT + SFT
& \noaux
& \makecell[l]{Image\\Language}
& \makecell[l]{Sim: LIBERO\\Real: Franka} \\

DualCoT-VLA~\cite{zhong2026dualcotvlavisuallinguisticchainthought}
& Qwen3-VL-4B
& SFT
& \noaux
& \makecell[l]{Image\\Language}
& \makecell[l]{Sim: LIBERO; RoboCasa GR1\\Real: AgileX Cobot} \\

dVLA~\cite{wen2025dvladiffusionvisionlanguageactionmodel}
& MMaDA
& SFT
& \noaux
& \makecell[l]{Image\\Language}
& \makecell[l]{Sim: LIBERO\\Real: Franka} \\

DeepThinkVLA~\cite{yin2026deepthinkvlaenhancingreasoningcapability}
& $\pi_0$-FAST
& SFT+RL
& \noaux
& \makecell[l]{Image\\Language}
& \makecell[l]{Sim: LIBERO, LIBERO-Plus, RoboTwin2.0\\Real: AGILEX ALOHA} \\

EO-1~\cite{qu2026eo1openunifiedembodied}
& Qwen2.5-VL
& PT+SFT
& \noaux
& \makecell[l]{Image\\Language}
& \makecell[l]{Sim: LIBERO, SimplerEnv\\Real: Franka/WidowX/AgiBot/SO100} \\
\midrule

\rowcolor[gray]{0.92}
\multicolumn{6}{l}{\textbf{Implicit Thinking: Latent Planning}} \\
\midrule
ThinkAct~\cite{huang2025thinkactvisionlanguageactionreasoningreinforced}
& Qwen2.5-VL
& SFT + RL
& \noaux
& \makecell[l]{Language\\Trajectory}
& \makecell[l]{Sim: LIBERO, SimplerEnv} \\

Fast-ThinkAct~\cite{huang2026fastthinkactefficientvisionlanguageactionreasoning}
& Qwen2.5-VL
& SFT + RL
& \noaux
& \makecell[l]{Language\\Trajectory}
& \makecell[l]{Sim: LIBERO, SimplerEnv, RoboTwin2.0} \\

RD-VLA~\cite{tur2026recurrentdepthvlaimplicittesttime}
& Qwen2.5-0.5B
& SFT + TBPTT
& \noaux
& Latent
& \makecell[l]{Sim: LIBERO; CALVIN\\Real: Bimanual YAM} \\

\midrule

\rowcolor[gray]{0.92}
\multicolumn{6}{l}{\textbf{Implicit Thinking: World Models}} \\
\midrule
LaST$_0$~\cite{liu2026last0latentspatiotemporalchainofthought}
& Janus-Pro
& PT + SFT
& \noaux
& Image
& \makecell[l]{Sim: RLBench; LIBERO\\Real: Franka/AgileX/TienKung} \\

DreamZero~\cite{ye2026worldactionmodelszeroshot}
& Wan2.1-I2V-14B
& PT + SFT
& \noaux
& Video
& \makecell[l]{Sim: PolaRiS; Genie Sim 3.0\\Real: AgiBot G1, DROID} \\

DreamVLA~\cite{zhang2025dreamvlavisionlanguageactionmodeldreamed}
& ViT-B
& PT + SFT
& \noaux
& WM
& \makecell[l]{Sim: CALVIN, LIBERO\\Real: Franka} \\

WorldVLA~\cite{cen2025worldvlaautoregressiveactionworld}
& Chameleon
& SFT
& \noaux
& WM
& \makecell[l]{Sim: LIBERO} \\

RynnVLA-002~\cite{cen2026rynnvla002unifiedvisionlanguageactionworld}
& Chameleon
& SFT
& \noaux
& WM
& \makecell[l]{Sim: LIBERO\\Real: SO100} \\
\midrule

\rowcolor[gray]{0.92}
\multicolumn{6}{l}{\textbf{Implicit Thinking: Video Representations}} \\
\midrule
VideoVLA~\cite{shen2025videovlavideogeneratorsgeneralizable}
& CogVideoX-5B
& PT + SFT
& \noaux
& Video
& \makecell[l]{Sim: SIMPLER\\Real: Realman} \\

UVA~\cite{li2025unifiedvideoactionmodel}
& MAR-B
& SFT
& \noaux
& Video
& \makecell[l]{Sim: PushT; ToolHang; LIBERO-10\\Real: ARX X5, UMI tasks} \\

mimic-video~\cite{pai2025mimicvideovideoactionmodelsgeneralizable}
& Cosmos-Predict2
& SFT
& \noaux
& Video
& \makecell[l]{Sim: SIMPLER; LIBERO\\Real: Franka} \\

S-VAM~\cite{yan2026svamshortcutvideoactionmodel}
& SVD
& SFT
& \noaux
& Video
& \makecell[l]{Sim: CALVIN, MetaWorld\\Real: AgileX Cobot} \\

FutureVLA~\cite{xu2026futurevlajointvisuomotorprediction}
& Qwen3-VL-4B
& PT + SFT
& \noaux
& latent visuomotor
& \makecell[l]{Sim: SimplerEnv, LIBERO, LIBERO-Plus\\Real: Franka} \\

Fast-WAM~\cite{yuan2026fastwamworldactionmodels}
& Wan2.2-5B
& SFT
& \noaux
& Video
& \makecell[l]{Sim: LIBERO; RoboTwin2.0\\Real: Galaxea R1 Lite} \\
\bottomrule
\end{tabular}
\end{adjustbox}
\vspace{-0.6em}
\end{table*}

\paragraph{Action-level planning.}
Action-level planning moves intermediate reasoning closer to control. ACoT-VLA represents thought through coarse action intentions and reference trajectories, while TCoT uses global and local trajectories as embodied reasoning tokens and switches between them for failure recovery~\citep{zhong2026acotvlaactionchainofthoughtvisionlanguageaction,li2026tcot}. These representations constrain end-effector motion more directly than language or image subgoals and are therefore well suited to tasks in which motion continuity and pose adjustment are central.

\paragraph{Multimodal thought.}
Multimodal approaches combine several reasoning carriers within one deployment procedure. CoA-VLA decomposes reasoning into object, grasp, spatial, and motion affordances. DualCoT-VLA performs visual and linguistic reasoning in parallel, dVLA jointly denoises visual subgoals, textual subgoals, and actions, and DeepThinkVLA aligns sequential reasoning with parallel action decoding. EO-1 further interleaves vision, language, and action tokens in a unified generation framework~\citep{li2025coavlaimprovingvisionlanguageactionmodels,zhong2026dualcotvlavisuallinguisticchainthought,wen2025dvladiffusionvisionlanguageactionmodel,yin2026deepthinkvlaenhancingreasoningcapability,qu2026eo1openunifiedembodied}. This direction weakens the boundary between reasoning and action generation, but it also makes supervision, latency attribution, and failure diagnosis more complex.

\subsubsection{Implicit Thinking}
\label{app:implicit_thinking}

\paragraph{Latent planning.}
Latent planning retains additional test-time computation without requiring a full human-readable reasoning trace. ThinkAct distills embodied plans into visual-plan latents, Fast-ThinkAct compresses verbal reasoning into language-aware latent chains, and RD-VLA repeatedly refines latent action representations through recurrent depth. \textit{mimic-video} uses the latent representation of a pretrained video model as a carrier of video-space action plans~\citep{huang2025thinkactvisionlanguageactionreasoningreinforced,huang2026fastthinkactefficientvisionlanguageactionreasoning,tur2026recurrentdepthvlaimplicittesttime,pai2025mimicvideovideoactionmodelsgeneralizable}. These methods trade direct interpretability for compact computation and may allocate more reasoning depth without emitting expensive language or image sequences.

\paragraph{World models.}
World-model approaches introduce predictive internal states that encode how observations, robot states, and actions may evolve. LaST$_0$ learns latent spatiotemporal reasoning from future RGB, geometry, and proprioception. DreamZero jointly models future world states and actions through a video diffusion backbone, while DreamVLA, WorldVLA, and RynnVLA-002 integrate world prediction with action generation in increasingly unified forms~\citep{liu2026last0latentspatiotemporalchainofthought,ye2026worldactionmodelszeroshot,zhang2025dreamvlavisionlanguageactionmodeldreamed,cen2025worldvlaautoregressiveactionworld,cen2026rynnvla002unifiedvisionlanguageactionworld}. Their value lies in dynamics-aware decision making, although accurate future prediction is not always necessary and may be computationally expensive at deployment.

\paragraph{Video-action representations.}
Video-action methods learn shared representations for visual dynamics and robot control. VideoVLA jointly predicts actions and future visual outcomes, UVA uses decoupled video and action decoders over a common latent representation, and S-VAM distills multi-step geometric and semantic foresight into a single forward pass. FutureVLA frames the task as joint visuomotor prediction, while Fast-WAM argues that much of the benefit may arise from representation learning during training rather than explicit future imagination at test time~\citep{shen2025videovlavideogeneratorsgeneralizable,li2025unifiedvideoactionmodel,yan2026svamshortcutvideoactionmodel,xu2026futurevlajointvisuomotorprediction,yuan2026fastwamworldactionmodels}. This line of work connects predictive visual structure with action generation while exposing an important design choice between explicit imagination and compact predictive features.

\subsection{Inference Steering and Decoding}
\label{app:inference_decoding_details}

Inference Steering and Decoding operates inside the computational path that converts multimodal representations into executable actions. The intervention target may be hidden activations, action logits, token sequences, sampling distributions, denoising trajectories, visual tokens, or cached features. The literature follows two broad directions. Representation Steering and Contrastive Decoding aim to improve reliability and task alignment, whereas Efficient Decoding reduces latency and redundant computation. Table~\ref{tab:inference_decoding_summary} summarizes the corresponding backbones, training requirements, auxiliary modules, intervention targets, and evaluation settings.

\begin{table*}[!htbp]
\centering
\scriptsize
\setlength{\tabcolsep}{3.2pt}
\renewcommand{\arraystretch}{1.13}
\caption{Taxonomy-oriented summary of \textit{Inference Steering and Decoding} papers reviewed in this section. ``Extra Training'' reports additional training or fitting used by the decoding or steering mechanism, rather than generic backbone pretraining. A red cross indicates that no separate training stage or external auxiliary module is required for that column.}
\label{tab:inference_decoding_summary}
\begin{adjustbox}{width=\textwidth}
\begin{tabular}{p{3.9cm} p{1.55cm} p{0.9cm} p{1.3cm} p{1.4cm} p{4.5cm}}
\toprule
\textbf{Method} & \textbf{Backbone} & \textbf{\makecell[l]{Extra\\Training}} & \textbf{\makecell[l]{Aux.\\Module}} & \textbf{Target} & \textbf{Evaluation} \\
\midrule

\rowcolor[gray]{0.92}
\multicolumn{6}{l}{\textbf{Representation Steering and Contrastive Decoding: Action Contrast}} \\
\midrule
PCD~\cite{wu2026policycontrastivedecodingrobotic}
& \makecell[l]{OpenVLA\\Octo, $\pi_0$}
& \noaux
& \makecell[l]{Track2Mask\\KDE-PM}
& Action
& \makecell[l]{Sim: SIMPLER\\Real: AgileX PIPER} \\

EOCD~\cite{QIU2026132507}
& OpenVLA
& \noaux
& EOCD
& Logits
& \makecell[l]{Sim: LIBERO} \\

TACO~\cite{yang2025steering}
& \makecell[l]{$\pi_0$, $\pi_{0.5}$\\OpenVLA}
& \noaux
& CFN verifier
& Action
& \makecell[l]{Sim: RoboTwin 2.0, RoboTwin, LIBERO,\\SimplerEnv\\Real: RealMan75} \\

Stable Language Guidance~\cite{zhan2026stable}
& \makecell[l]{$\pi_0$, $\pi_{0.5}$}
& SFT
& \noaux
& \makecell[l]{Language\\Action}
& \makecell[l]{Sim: LIBERO} \\

SCALE~\cite{choi2026scaleselfuncertaintyconditionedadaptive}
& \makecell[l]{OpenVLA\\$\pi_0$-FAST\\SpatialVLA}
& \noaux
& \noaux
& \makecell[l]{Attention\\Action}
& \makecell[l]{Sim: LIBERO, SIMPLER, LIBERO-Pro\\Real: UR10e} \\
\midrule

\rowcolor[gray]{0.92}
\multicolumn{6}{l}{\textbf{Representation Steering and Contrastive Decoding: Activation Steering}} \\
\midrule
COAST~\cite{miao2026contrastiveconceptoractivationsteering}
& \makecell[l]{$\pi_{0.5}$, $\pi_0$-FAST\\GR00T, DP}
& \noaux
& Conceptor gate
& Hidden states
& \makecell[l]{Sim: MetaWorld, LIBERO, RoboCasa\\Real: DROID} \\

Step-wise Language Sensitivity~\cite{dong2026doeslanguagemattermultilingual}
& \makecell[l]{OpenVLA-OFT\\$\pi_{0.5}$}
& \noaux
& Reference set
& Hidden states
& \makecell[l]{Sim: LIBERO} \\

VLA-Pilot~\cite{li2026deployingvlafinetuningplugandplay}
& \makecell[l]{DiVLA\\RDT-1B}
& \noaux
& \makecell[l]{GPT-4o\\DINO/SAM}
& Action
& \makecell[l]{Sim: RoboTwin, ManiSkill3\\Real: DOBOT} \\

SAE Steering~\cite{khan2025controlling}
& LLaMA3-8B
& \noaux
& SAE
& SAE feature
& \makecell[l]{Sim: SimplerEnv} \\

Sparse Autoencoders~\cite{swann2026sparseautoencodersrevealinterpretable}
& \makecell[l]{$\pi_{0.5}$\\OpenVLA}
& \noaux
& SAE
& SAE feature
& \makecell[l]{Sim: LIBERO\\Real: DROID} \\
\midrule

\rowcolor[gray]{0.92}
\multicolumn{6}{l}{\textbf{Efficient Decoding and Inference Acceleration: Action Decoding}} \\
\midrule
PD-VLA~\cite{song2026pdvlaacceleratingvisionlanguageactionmodel}
& \makecell[l]{LLaVA-VLA\\OpenVLA-OFT}
& \noaux
& \noaux
& Action tokens
& \makecell[l]{Sim: CALVIN, LIBERO\\Real: Unitree Z1-Pro} \\

Spec-VLA~\cite{wang2025specvlaspeculativedecodingvisionlanguageaction}
& OpenVLA
& \noaux
& Drafter
& Action tokens
& \makecell[l]{Sim: LIBERO} \\

KERV~\cite{zheng2026kervkinematicrectifiedspeculativedecoding}
& OpenVLA
& \noaux
& \makecell[l]{Drafter\\KF}
& Action tokens
& \makecell[l]{Sim: LIBERO} \\

HeiSD~\cite{zheng2026heisdhybridspeculativedecoding}
& OpenVLA
& \noaux
& \makecell[l]{Drafter\\DB}
& Action tokens
& \makecell[l]{Sim: LIBERO\\Real: AgileX PIPER} \\
\midrule

FASTER~\cite{lu2026faster}
& \makecell[l]{$\pi_{0.5}$\\X-VLA}
& FT
& \makecell[l]{HAS\\scheduler}
& \makecell[l]{Action\\sampling}
& \makecell[l]{Sim: LIBERO; CALVIN\\Real: AgileX Cobot} \\
\midrule

\rowcolor[gray]{0.92}
\multicolumn{6}{l}{\textbf{Efficient Decoding and Inference Acceleration: Temporal Reuse}} \\
\midrule
VLA-Cache~\cite{xu2025vlacacheefficientvisionlanguageactionmanipulation}
& \makecell[l]{OpenVLA\\CogAct\\OpenVLA-OFT}
& \noaux
& \noaux
& KV cache
& \makecell[l]{Sim: LIBERO, SIMPLER\\Real: Kinova Jaco2} \\

FlashVLA~\cite{tan2025thinktwiceactonce}
& OpenVLA
& \noaux
& FlashTrigger
& \makecell[l]{Action\\Visual tokens}
& \makecell[l]{Sim: LIBERO,VLABench} \\
\midrule

\rowcolor[gray]{0.92}
\multicolumn{6}{l}{\textbf{Efficient Decoding and Inference Acceleration: Token Compression}} \\
\midrule
VLA-IAP~\cite{cheng2026vlaiaptrainingfreevisualtoken}
& \makecell[l]{$\pi_0$, $\pi_{0.5}$\\OpenVLA-OFT\\DreamVLA}
& \noaux
& \makecell[l]{Geometric\\semantic\\motion priors}
& \makecell[l]{Visual tokens}
& \makecell[l]{Sim: LIBERO\\Real: robot platform} \\

SpecPrune-VLA~\cite{wang2026specprunevlaacceleratingvisionlanguageactionmodels}
& OpenVLA-OFT
& \noaux
& \makecell[l]{Action-aware\\controller}
& \makecell[l]{Visual tokens}
& \makecell[l]{Sim: LIBERO} \\

EfficientVLA~\cite{yang2025efficientvlatrainingfreeaccelerationcompression}
& CogACT
& \noaux
& \makecell[l]{Token filter\\Cache}
& \makecell[l]{Layers\\Visual tokens\\Diffusion cache}
& \makecell[l]{Sim: SIMPLER} \\
\bottomrule
\end{tabular}
\end{adjustbox}
\vspace{-0.6em}
\end{table*}


\subsubsection{Representation Steering and Contrastive Decoding}
\label{app:representation_steering}

\paragraph{Action contrast.}
Action-contrast methods construct counterfactual or reference conditions and use their differences to modify the action distribution. PCD contrasts predictions under the original image and a target-masked image, EOCD applies entropy-aware contrast between clean and corrupted visual inputs, and Stable Language Guidance contrasts language-conditioned and language-free action scores. TACO and SCALE extend this perspective through test-time distributional steering and uncertainty-conditioned visual-action control~\citep{wu2026policycontrastivedecodingrobotic,QIU2026132507,zhan2026stable,yang2025steering,choi2026scaleselfuncertaintyconditionedadaptive}. These methods are often lightweight, but their reliability depends on whether the counterfactual input or residual direction accurately isolates the source of the failure.

\paragraph{Activation steering.}
Activation steering intervenes directly in internal feature space. COAST estimates success- and failure-associated subspaces from rollout activations and gates the action expert accordingly. Step-wise Language Sensitivity identifies execution steps at which language materially affects the policy and aligns representations only at those steps. VLA-Pilot performs plug-and-play action steering with external perceptual components, while sparse-autoencoder methods identify interpretable latent directions for gripper state, target selection, and other action-relevant concepts~\citep{miao2026contrastiveconceptoractivationsteering,dong2026doeslanguagemattermultilingual,li2026deployingvlafinetuningplugandplay,khan2025controlling,swann2026sparseautoencodersrevealinterpretable}. Compared with logit-level steering, these methods can target finer internal mechanisms, but they are more sensitive to layer selection, feature quality, and task-specific activation data.

\subsubsection{Efficient Decoding and Inference Acceleration}
\label{app:efficient_decoding}

\paragraph{Action decoding.}
Action-decoding methods target the serial or iterative cost of generating action chunks. PD-VLA replaces token-by-token decoding with parallel fixed-point refinement. Spec-VLA introduces draft-and-verify decoding with relaxed acceptance, while KERV and HeiSD incorporate kinematic correction, retrieval, and stage-dependent switching into speculative decoding. FASTER addresses flow-based policies through a learned scheduler for real-time action sampling~\citep{song2026pdvlaacceleratingvisionlanguageactionmodel,wang2025specvlaspeculativedecodingvisionlanguageaction,zheng2026kervkinematicrectifiedspeculativedecoding,zheng2026heisdhybridspeculativedecoding,lu2026faster}. These methods show that acceleration must preserve motion continuity and kinematic feasibility rather than relying only on token agreement.

\paragraph{Temporal reuse.}
Temporal reuse exploits the continuity of consecutive control cycles. VLA-Cache reuses key--value states for visual tokens that change little across frames, while FlashVLA reuses actions during stable phases and retains informative visual tokens according to their contribution~\citep{xu2025vlacacheefficientvisionlanguageactionmanipulation,tan2025thinktwiceactonce}. This form of reuse is deliberately short-lived. It accelerates neighboring control steps but differs from Deployment-State Reuse, which retains memories, demonstrations, and skills over longer horizons.

\paragraph{Token compression.}
Token-compression methods reduce the multimodal context processed at each policy call. VLA-IAP preserves interaction-relevant geometric and semantic-motion anchors, SpecPrune-VLA adapts pruning to the current action and action history, and EfficientVLA jointly compresses language layers, visual tokens, and diffusion computation~\citep{cheng2026vlaiaptrainingfreevisualtoken,wang2026specprunevlaacceleratingvisionlanguageactionmodels,yang2025efficientvlatrainingfreeaccelerationcompression}. The central challenge is to remove redundant perception without discarding visually subtle regions that determine contact, support, or precise spatial alignment.

\subsection{Verification}
\label{app:verification_details}

Verification begins after candidate actions or action sequences have been produced. It places these outputs into a reliability-arbitration process before or during physical commitment. Candidate Verification and Selection compares alternative behaviors, whereas Uncertainty, Safety, and Execution Commitment determines whether an action should be executed, constrained, shortened, interrupted, or deferred. Table~\ref{tab:verification_summary} reports the principal verification signals and auxiliary components used by representative systems.


\subsubsection{Candidate Verification and Selection}
\label{app:candidate_verification}

\paragraph{VLM verifiers.}
VLM-verifier methods generate or perturb multiple action candidates and use a visual-language evaluator to select among them. RoboMonkey combines test-time sampling with VLM-based action selection, CoVer-VLA jointly expands instruction variants and action candidates, and Action Draft and Verify ranks candidate chunks through a self-verifying framework~\citep{kwok2025robomonkey,kwok2026scaling,zhao2026action}. These methods add semantic and perceptual arbitration without modifying the base policy, although the verifier may not accurately capture fine-grained control quality.

\begin{table*}[!htbp]
\centering
\scriptsize
\setlength{\tabcolsep}{3.2pt}
\renewcommand{\arraystretch}{1.13}
\caption{Taxonomy-oriented summary of \textit{Verification} papers reviewed in this section. ``Extra Training'' reports only method-specific optimization applied to the VLA policy itself; training, calibration, or fitting of auxiliary components is not counted in this column. ``Aux. Module'' lists the principal additional component using its canonical name, while ``Signal'' reports the score or statistic used for selection, intervention, or control. A red cross indicates that no separate VLA training stage or auxiliary module is required.}
\label{tab:verification_summary}
\begin{adjustbox}{width=\textwidth}
\begin{tabular}{p{4.4cm} p{2.25cm} p{1.25cm} p{2.45cm} p{1.85cm} p{4.00cm}}
\toprule
\textbf{Method}
& \textbf{Backbone}
& \makecell[c]{\textbf{Extra}\\\textbf{Training}}
& \makecell[c]{\textbf{Aux.}\\\textbf{Module}}
& \textbf{Signal}
& \textbf{Evaluation} \\
\midrule

\rowcolor[gray]{0.92}
\multicolumn{6}{l}{\textbf{Candidate Verification and Selection: VLM Verifiers}} \\
\midrule
RoboMonkey~\cite{kwok2025robomonkey}
& OpenVLA
& \noaux
& VLM
& VLM score
& \makecell[l]{Sim: SimplerEnv, LIBERO-Long\\Real: WidowX 250S} \\

CoVer-VLA~\cite{kwok2026scaling}
& \makecell[l]{$\pi_0$, $\pi_{0.5}$}
& \noaux
& CoVer
& \makecell[l]{Contrastive\\score}
& \makecell[l]{Sim: SimplerEnv, PolaRiS\\Real: WidowX} \\

Action Draft and Verify~\cite{zhao2026action}
& \makecell[l]{Qwen2.5-VL-3B\\InternVL3.5-2B\\$\pi_{0.5}$}
& SFT
& \noaux
& PPL
& \makecell[l]{Sim: LIBERO, RoboTwin 2.0\\Real: xArm, DaHuan gripper} \\
\midrule

\rowcolor[gray]{0.92}
\multicolumn{6}{l}{\textbf{Candidate Verification and Selection: Value Critics}} \\
\midrule
RoVer~\cite{dai2025rover}
& \makecell[l]{GR-1, DiTA\\Diffusion Policy\\MoDE}
& \noaux
& PRM
& Reward
& \makecell[l]{Sim: CALVIN\\Real: Dobot dual-arm} \\

V-GPS~\cite{nakamoto2024steering}
& \makecell[l]{Octo, RT-1-X\\OpenVLA}
& \noaux
& Q-fn.
& Value
& \makecell[l]{Sim: SimplerEnv\\Real: WidowX} \\

Hume~\cite{song2025hume}
& \makecell[l]{PaliGemma\\DINOv2-S}
& SFT
& Value head
& Q-value
& \makecell[l]{Sim: LIBERO, SimplerEnv, Push-T\\
Real: WidowX 250S, Franka Emika Panda\\ AgiBot G-1} \\

VLA-ATTC~\cite{li2026vlaattc}
& \makecell[l]{$\pi_0$, $\pi_{0.5}$}
& \noaux
& RAC
& \makecell[l]{Uncertainty\\Preference}
& \makecell[l]{Sim: LIBERO-Long\\Real: AgileX Piper} \\
\midrule

\rowcolor[gray]{0.92}
\multicolumn{6}{l}{\textbf{Candidate Verification and Selection: Outcome Logic}} \\
\midrule
MG-Select~\cite{jang2025verifier}
& \makecell[l]{$\pi_0$-FAST\\OpenVLA}
& \noaux
& \noaux
& KL div.
& \makecell[l]{Sim: RoboCasa, SimplerEnv, LIBERO\\
Real: Franka Research 3} \\

TACO~\cite{yang2025steering}
& \makecell[l]{$\pi_0$, $\pi_{0.5}$\\OpenVLA, RDT-1B}
& \noaux
& CFN
& Density
& \makecell[l]{Sim: RoboTwin 1.0, RoboTwin 2.0\\
LIBERO, SimplerEnv\\
Real: RealMan RM75-6F} \\

Do What You Say~\cite{wu2025you}
& $\pi_0$
& SFT
& \makecell[l]{Simulator+ VLM}
& Alignment
& \makecell[l]{Sim: LIBERO} \\

SafePlan~\cite{obi2025safeplan}
& \makecell[l]{GPT-4o, Gemini 1.5 Pro\\Gemini 2.0 Flash}
& \noaux
& Logic-CoT
& Constraint
& \makecell[l]{Sim: AI2-THOR} \\
\midrule

\rowcolor[gray]{0.92}
\multicolumn{6}{l}{\textbf{Uncertainty, Safety, and Execution Commitment: Confidence}} \\
\midrule
Ask Before You Act~\cite{karli2025ask}
& $\pi_0$-FAST
& \noaux
& Human
& \makecell[l]{Token\\uncertainty}
& \makecell[l]{Sim: N/R} \\

ReconVLA~\cite{chen2026reconvla}
& \makecell[l]{$\pi_0$\\OpenVLA-OFT}
& \noaux
& CQR + SMD
& Uncertainty
& \makecell[l]{Sim: LIBERO-Object\\Real: UR5} \\

Confidence Calibration~\cite{zollo2025confidence}
& \makecell[l]{OpenVLA, MolmoAct\\UniVLA, NORA}
& \noaux
& \makecell[l]{Platt /Ensemble}
& Confidence
& \makecell[l]{Sim: LIBERO} \\

VLAConf~\cite{huang2026vlaconf}
& \makecell[l]{OpenVLA-OFT\\$\pi_{0.5}$}
& \noaux
& Conf. head
& \makecell[l]{Anomaly\\score}
& \makecell[l]{Sim: LIBERO, LIBERO-Pro, LIBERO-Plus\\
Real: Franka} \\
\midrule

\rowcolor[gray]{0.92}
\multicolumn{6}{l}{\textbf{Uncertainty, Safety, and Execution Commitment: Failure Risk}} \\
\midrule
Critical Uncertainty~\cite{tang2026shifting}
& OpenVLA
& \noaux
& \noaux
& Uncertainty
& \makecell[l]{Sim: LIBERO} \\

SAFE~\cite{gu2026safe}
& \makecell[l]{OpenVLA, $\pi_0$\\$\pi_0$-FAST}
& \noaux
& SAFE
& \makecell[l]{Failure\\score}
& \makecell[l]{Sim: LIBERO, SimplerEnv\\
Real: Franka Emika Panda, WidowX} \\

FIPER~\cite{romer2026failure}
& \makecell[l]{Diffusion\\Flow matching}
& \noaux
& \makecell[l]{RND-OE + ACE}
& \makecell[l]{OOD\\Entropy}
& \makecell[l]{Sim: D3IL, Push-T\\
Real: Franka, mobile manipulator} \\
\midrule

\rowcolor[gray]{0.92}
\multicolumn{6}{l}{\textbf{Uncertainty, Safety, and Execution Commitment: Safety Layers}} \\
\midrule
VLSA~\cite{hu2025vlsa}
& \makecell[l]{$\pi_{0.5}$\\$\pi_0$-FAST}
& \noaux
& AEGIS
& CBF
& \makecell[l]{Sim: SafeLIBERO\\Real: Franka Emika Panda} \\

SafeVLA~\cite{zhang2026safevla}
& SPOC-DINOv2
& Safe RL
& \noaux
& Cost
& \makecell[l]{Sim: Safety-CHORES} \\

CompliantVLA-adaptor~\cite{zhang2026compliantvla}
& \makecell[l]{RDT-1B, $\pi_0$, $\pi_{0.5}$\\OpenVLA-OFT}
& \noaux
& VLM + VIC
& Force
& \makecell[l]{Sim: LIBERO, ManiSkill\\
Real: Franka Emika Panda} \\

BYOVLA~\cite{hancock2025run}
& \makecell[l]{Octo-B\\OpenVLA}
& \noaux
& \makecell[l]{VLM +\\Editor}
& Sensitivity
& \makecell[l]{Real: WidowX 250S} \\

DroneVLA~\cite{mehboob2026dronevla}
& TinyVLA-style
& N/R
& DINO + A*
& Path cost
& \makecell[l]{Sim: Unity\\Real: custom quadrotor} \\
\midrule

\rowcolor[gray]{0.92}
\multicolumn{6}{l}{\textbf{Uncertainty, Safety, and Execution Commitment: Horizon Control}} \\
\midrule
AutoHorizon~\cite{wang2026vla}
& \makecell[l]{$\pi_{0.5}$\\GR00T N1.5}
& \noaux
& \noaux
& Attention
& \makecell[l]{Sim: LIBERO, RoboTwin\\
Real: Franka Research 3} \\

A3~\cite{chen2026dynamic}
& \makecell[l]{$\pi_0$, $\pi_{0.5}$\\GR00T}
& \noaux
& \noaux
& Consistency
& \makecell[l]{Sim: LIBERO, ManiSkill, MetaWorld\\
Real: AgileX Piper} \\

NanoVLA~\cite{chen2025nanovla}
& NanoVLA-S/L/R
& SFT
& Router
& Success prob.
& \makecell[l]{Sim: LIBERO, LIBERO-90\\Real: SO-ARM101} \\

AAC~\cite{liang2026adaptive}
& \makecell[l]{GR00T N1.5\\$\pi_{0.5}$}
& \noaux
& \noaux
& Entropy
& \makecell[l]{Sim: RoboCasa, LIBERO, LIBERO-Pro\\
Real: RealMan arm} \\
\bottomrule
\end{tabular}
\end{adjustbox}
\vspace{-0.6em}
\end{table*}

\paragraph{Value critics.}
Value- and critic-based methods score candidates according to expected task progress or success. RoVer uses a robot process reward model, V-GPS applies an offline-RL value function, Hume estimates state-action values during candidate sampling, and VLA-ATTC combines relative action criticism with adaptive test-time computation~\citep{dai2025rover,nakamoto2024steering,song2025hume,li2026vlaattc}. These methods provide a control-oriented signal, but their gains depend on critic calibration and coverage of the states encountered by the deployed policy.

\paragraph{Outcome logic.}
Outcome-oriented methods verify distributional support, predicted consequences, or high-level legality. MG-Select constructs a reference action distribution under randomized conditions, TACO uses density-based evidence, Do What You Say checks runtime reasoning-action alignment, and SafePlan combines formal constraints with chain-of-thought planning~\citep{jang2025verifier,yang2025steering,wu2025you,obi2025safeplan}. This category broadens verification beyond a single scalar score, but the logical or simulated abstraction may omit low-level physical failure modes.

\subsubsection{Uncertainty, Safety, and Execution Commitment}
\label{app:execution_commitment}

\paragraph{Confidence.}
Confidence methods estimate when a policy should proceed autonomously or request intervention. Ask Before You Act derives token-level uncertainty, ReconVLA combines conformal and distributional estimates, post-hoc calibration methods adjust the confidence of existing VLAs, and VLAConf learns task-success confidence from internal and behavioral signals~\citep{karli2025ask,chen2026reconvla,zollo2025confidence,huang2026vlaconf}. The main difficulty is that confidence in the action distribution is not necessarily equivalent to confidence in physical task success.

\paragraph{Failure risk.}
Failure-risk estimation focuses on identifying critical moments and out-of-distribution behavior. Critical Uncertainty concentrates uncertainty estimation on execution stages where errors are consequential, SAFE learns multitask failure detection, and FIPER predicts runtime failure for generative robot policies~\citep{tang2026shifting,gu2026safe,romer2026failure}. These methods can trigger intervention or recovery, but they require representative failures and careful control of false alarms.

\paragraph{Safety layers.}
Safety layers constrain or edit actions before they reach the robot. VLSA combines a VLA with a plug-and-play safety constraint layer, SafeVLA introduces constrained safety alignment, and CompliantVLA-adaptor uses vision-language guidance with variable-impedance control for contact-rich manipulation. BYOVLA edits observations to suppress unsafe visual sensitivities, while DroneVLA combines VLA decisions with geometric path planning~\citep{hu2025vlsa,zhang2026safevla,zhang2026compliantvla,hancock2025run,mehboob2026dronevla}. These systems improve physical reliability by adding explicit constraints, but they may also reduce task efficiency or create conflicts between semantic intent and low-level safety control.

\paragraph{Horizon control.}
Horizon-control methods determine how much of an action chunk can be committed before re-observation. AutoHorizon estimates the reliable execution length from internal signals, A3 uses action consistency to adapt chunk size, NanoVLA learns routing or horizon decisions, and AAC selects chunk length from predictive uncertainty~\citep{wang2026vla,chen2026dynamic,chen2025nanovla,liang2026adaptive}. This perspective treats execution commitment as a continuous decision rather than a binary accept-or-reject operation.

\subsection{Adaptation}
\label{app:adaptation_details}

Adaptation concerns how a VLA system changes subsequent behavior after entering closed-loop interaction. It operates on an intermediate time scale between a single policy call and long-term experience accumulation. Execution-Time Fast-Slow Scheduling changes when different reasoning, control, or sensory pathways are invoked. Feedback-Driven Closed-Loop Adaptation and Recovery changes the control path or policy behavior according to progress, contact, failure, or reward signals. Table~\ref{tab:adaptation_summary} summarizes the update targets and feedback signals used by representative methods.


\subsubsection{Execution-Time Fast-Slow Scheduling}
\label{app:fast_slow_scheduling}

\paragraph{Fixed-frequency switching.}
Fixed-frequency systems decouple slow semantic reasoning from fast action control through predefined operating rates. DuoCore-FS passes representations from a slow VLM process to a fast action expert, FiS-VLA embeds high-frequency execution within a slower reasoning system, and AT-VLA separates a slow visual-language stream from a fast tactile response stream~\citep{zou2025asynchronous,chen2025fast,li2026atvla}. This architecture prevents expensive reasoning from blocking real-time control, although a fixed schedule may not respond efficiently to sudden failures or task-stage transitions.

\begin{table*}[!htbp]
\centering
\scriptsize
\setlength{\tabcolsep}{3.2pt}
\renewcommand{\arraystretch}{1.13}
\caption{Taxonomy-oriented summary of \textit{Adaptation} papers reviewed in this section. ``Extra Training'' reports method-specific updates to the VLA backbone. Training of a separate critic, controller, world model, or adaptation head is reported under ``Aux.\ Module.'' A red cross indicates that no corresponding VLA training stage or external auxiliary module is required.}
\label{tab:adaptation_summary}
\begin{adjustbox}{width=\textwidth}
\begin{tabular}{
    p{2.80cm}  
    p{1.95cm}  
    p{2.30cm}  
    p{2.00cm}  
    p{1.20cm}  
    p{3.30cm}  
}
\toprule
\textbf{Method}
& \textbf{Backbone}
& \textbf{Extra Training}
& \textbf{Aux. Module}
& \textbf{Signal}
& \textbf{Evaluation} \\
\midrule

\rowcolor[gray]{0.92}
\multicolumn{6}{l}{\textbf{Execution-Time Fast-Slow Scheduling: Fixed-Frequency Switching}} \\
\midrule

DuoCore-FS~\cite{zou2025asynchronous}
& $\pi_0$-FAST
& Co-train
& \noaux
& Frequency
& Real: Astribot S1 \\

FiS-VLA~\cite{chen2025fast}
& LLaMA2-7B
& Co-train
& \noaux
& Frequency
& \makecell[l]{Sim: RLBench\\Real: AgileX, AlphaBot} \\

AT-VLA~\cite{li2026atvla}
& GO-1
& FT
& \noaux
& Tactile
& Real: AgiBot Genie1 \\
\midrule

\rowcolor[gray]{0.92}
\multicolumn{6}{l}{\textbf{Execution-Time Fast-Slow Scheduling: Adaptive Switching}} \\
\midrule

OneTwoVLA~\cite{lin2025onetwovla}
& $\pi_0$
& Co-train
& \noaux
& Mode token
& Real: Franka, ARX \\

MoTVLA~\cite{huang2025motvla}
& BAGEL
& SFT + DP
& \noaux
& Prompt
& Sim: ManiSkill \\

FAVLA~\cite{li2026favla}
& $\pi_0$
& LoRA
& \noaux
& Force
& Real: Monte \\
\midrule

\rowcolor[gray]{0.92}
\multicolumn{6}{l}{\textbf{Feedback-Driven Closed-Loop Adaptation and Recovery: Feedback Correction}} \\
\midrule

VLA-Touch~\cite{bi2026vla}
& RDT-1B
& \noaux
& \makecell[l]{VLM planner\\TLM\\Controller}
& Tactile
& Real: Franka Panda \\

See-Plan-Rewind~\cite{dai2026see}
& MolmoAct
& LoRA
& \noaux
& Progress
& Sim: LIBERO, LIBERO-Plus \\

Critic-in-the-Loop~\cite{yi2026critic}
& $\pi_{0.5}$
& SFT
& Critic
& \makecell[l]{Progress\\Failure}
& Real: Cobot Magic ALOHA \\

VLA-in-the-Loop~\cite{xu2026vlaintheloop}
& CogACT
& \noaux
& Composite WM
& Feasibility
& \makecell[l]{Sim: SIMPLER, LIBERO\\Real: Xiaomi Robot, ALOHA} \\
\midrule

\rowcolor[gray]{0.92}
\multicolumn{6}{l}{\textbf{Feedback-Driven Closed-Loop Adaptation and Recovery: Feedback Learning}} \\
\midrule

PDF~\cite{zang2026test}
& OpenVLA, JAT
& \noaux
& Perturb. head
& \makecell[l]{Uncertainty\\Reward}
& Sim: LIBERO, Atari-57 \\

EVOLVE-VLA~\cite{bai2025evolve}
& OpenVLA-OFT
& Online RL
& VLAC
& Progress
& Sim: LIBERO \\

Agentic-VLA~\cite{jin2026agentic}
& OpenVLA-OFT
& Online RL
& \makecell[l]{Agents\\Memory}
& Reward
& Sim: LIBERO, RoboTwin 2.0 \\
\bottomrule
\end{tabular}
\end{adjustbox}
\vspace{-0.6em}
\end{table*}

\paragraph{Adaptive switching.}
Adaptive systems make the scheduling decision depend on the current execution state. OneTwoVLA switches between direct acting and explicit reasoning at critical moments, MoTVLA coordinates a generalist and robot-domain experts within a mixture architecture, and FAVLA adjusts control frequency according to predicted force variation~\citep{lin2025onetwovla,huang2025motvla,li2026favla}. Adaptive switching better matches variable task demands but requires reliable gating signals and alignment between slow and fast pathways.

\subsubsection{Feedback-Driven Closed-Loop Adaptation and Recovery}
\label{app:feedback_adaptation}

\paragraph{Feedback correction and recovery.}
Feedback-correction methods detect deviations and change the control path without continuously updating the base policy. VLA-Touch uses tactile feedback at both planning and action levels. See-Plan-Rewind monitors progress and triggers rewind instructions, Critic-in-the-Loop returns control to a planner after detecting stagnation or failure, and VLA-in-the-Loop invokes a world model at high-risk moments to assess feasibility and generate a corrected continuation~\citep{bi2026vla,dai2026see,yi2026critic,xu2026vlaintheloop}. These methods limit error accumulation through event-triggered correction, rollback, or replanning.

\paragraph{Feedback learning.}
Feedback learning converts deployment outcomes into update signals. PDF learns a perturbation module from delayed feedback without fine-tuning the base VLA. EVOLVE-VLA performs online optimization using learned progress signals, while Agentic-VLA combines subgoal decomposition, a critic, experience memory, and online policy improvement~\citep{zang2026test,bai2025evolve,jin2026agentic}. This stronger form of adaptation can specialize the system to its deployment distribution, but it also requires safe exploration, reliable rewards, and validation mechanisms that prevent catastrophic degradation.

\subsection{Deployment-State Reuse}
\label{app:deployment_state_reuse_details}

Deployment-State Reuse extends decision making beyond the current policy call. It retains or retrieves observations, hidden states, trajectories, demonstrations, parameters, skills, or knowledge that can support later rounds of reasoning, decoding, verification, or adaptation. Internal Memory Construction and Experience Evolution uses state produced by the system's own interaction history. External Knowledge, Tool Use, and Skill Reuse draws on resources prepared outside the current deployment trajectory. Table~\ref{tab:deployment_state_reuse_summary} compares the retained or retrieved state and the interfaces through which it is reused.


\subsubsection{Internal Memory Construction and Experience Evolution}
\label{app:internal_memory}

\paragraph{Context memory.}
Context memory addresses partial observability and long-horizon task progress. MemoryVLA and MemoryVLA++ retrieve perceptual and cognitive context, with the latter also incorporating future imagination. EchoVLA maintains scene and episodic memories for mobile manipulation, while Spatial Memory explicitly stores object-level spatial structure for out-of-view targets. PrediMem and MemER use keyframe buffers and high-level planners to select compact historical evidence~\citep{shi2026memoryvla,shi2026memoryvlatemporalmodelingmemory,lin2025echovla,li2026spatialmemoryoutofvisionmanipulation,lei2026robomemarenacomprehensivechallengingrobotic,sridhar2025memerscalingmemoryrobot}. These systems improve temporal continuity but must decide what to store, when to update it, and how to avoid stale or misleading context.

\paragraph{Experience memory.}
Experience memory stores task-level successes, failures, or adapted behaviors for later reuse. EvoVLA accumulates and retrieves deployment experience to support self-evolution, SOMA organizes multiple memory sources for strategic reuse, and ECHO maintains hierarchical experience across temporal scales~\citep{liu2025evovlaselfevolvingvisionlanguageactionmodel,li2026somastrategicorchestrationmemoryaugmented,hu2026echocontinuoushierarchicalmemory}. Compared with context memory, these methods operate at a more abstract level and aim to transfer validated experience across tasks or episodes.

\paragraph{Action memory.}
Action memory stores reusable motion segments or successful local behaviors. Retrieve-then-Steer retrieves success memories and uses them to steer current action generation, while RT-Cache reuses retrieved action segments for real-time execution~\citep{zhao2026retrievethensteeronlinesuccessmemory,kwon2025rtcachetrainingfreeretrievalrealtime}. This approach can reduce inference cost and improve consistency, but action reuse is safe only when the retrieved state and embodiment are sufficiently compatible with the current situation.

\begin{table*}[!htbp]
\centering
\scriptsize
\setlength{\tabcolsep}{3.2pt}
\renewcommand{\arraystretch}{1.05}
\caption{Taxonomy-oriented summary of \textit{Deployment-State Reuse} papers reviewed in this section. ``Extra Training'' reports only method-specific optimization applied to the VLA policy itself; training or fitting of memory encoders, retrievers, world models, and other auxiliary components is reported under ``Aux.\ Module.'' ``State'' denotes the information retained or retrieved at deployment. A red cross indicates that no separate VLA training stage or auxiliary module is required.}
\label{tab:deployment_state_reuse_summary}
\begin{adjustbox}{width=\textwidth}
\begin{tabular}{
    p{3.80cm}  
    p{2.00cm}  
    p{1.45cm}  
    p{2.30cm}  
    p{1.50cm}  
    p{4.00cm}  
}
\toprule
\textbf{Method}
& \textbf{Backbone}
& \makecell[c]{\textbf{Extra}\\\textbf{Training}}
& \makecell[c]{\textbf{Aux.}\\\textbf{Module}}
& \textbf{State}
& \textbf{Evaluation} \\
\midrule

\rowcolor[gray]{0.92}
\multicolumn{6}{l}{\textbf{Internal Memory Construction and Experience Evolution: Context Memory}} \\
\midrule

MemoryVLA~\cite{shi2026memoryvla}
& Prismatic-7B
& SFT
& PCMB
& Context
& \makecell[l]{Sim: SIMPLER, LIBERO,\\Mikasa-Robo\\Real: Franka, WidowX} \\

MemoryVLA++~\cite{shi2026memoryvlatemporalmodelingmemory}
& Prismatic-7B
& SFT
& \makecell[l]{PCMB\\World model}
& \makecell[l]{Context\\Future}
& \makecell[l]{Sim: LIBERO, SIMPLER,\\Mikasa-Robo, CALVIN,\\LIBERO-Plus\\Real: WidowX, Franka, ARX5} \\

EchoVLA~\cite{lin2025echovla}
& \makecell[l]{SigLIP, PointAttn\\Diffusion policy}
& BC train
& \makecell[l]{Scene memory\\Episodic memory}
& Context
& \makecell[l]{Sim: RoboCasa\\Real: TidyBot++} \\

Spatial Memory~\cite{li2026spatialmemoryoutofvisionmanipulation}
& Qwen-GR00T
& SFT
& Spatial mem.
& Spatial map
& \makecell[l]{Sim: RoboCasa, SIMPLER\\Real: Realman ZM73} \\

PrediMem~\cite{lei2026robomemarenacomprehensivechallengingrobotic}
& \makecell[l]{Qwen3-VL\\S1 VLA}
& SFT
& \makecell[l]{Pred. head\\Dual buffer}
& Keyframes
& \makecell[l]{Sim: RoboMemArena\\Real: AgileX Mobile ALOHA} \\

MemER~\cite{sridhar2025memerscalingmemoryrobot}
& \makecell[l]{Qwen2.5-VL\\$\pi_{0.5}$}
& SFT
& Keyframe filter
& Keyframes
& Real: Franka \\
\midrule

\rowcolor[gray]{0.92}
\multicolumn{6}{l}{\textbf{Internal Memory Construction and Experience Evolution: Experience Memory}} \\
\midrule

EvoVLA~\cite{liu2025evovlaselfevolvingvisionlanguageactionmodel}
& OpenVLA-OFT
& Online RL
& \makecell[l]{SAR, POE\\LHM}
& Experience
& \makecell[l]{Sim: Discoverse-L\\Real: AIRBOT-Play} \\

SOMA~\cite{li2026somastrategicorchestrationmemoryaugmented}
& \makecell[l]{$\pi_0$, $\pi_{0.5}$\\SmolVLA}
& \noaux
& \makecell[l]{Dual mem.\\RAG\\LLM, MCP}
& Experience
& Sim: LIBERO-PRO, LIBERO-SOMA \\

ECHO~\cite{hu2026echocontinuoushierarchicalmemory}
& $\pi_0$
& \noaux
& \makecell[l]{HAE\\Memory tree}
& \makecell[l]{Hidden\\states}
& \makecell[l]{Sim: LIBERO, LIBERO-Plus\\Real: Franka Panda} \\
\midrule

\rowcolor[gray]{0.92}
\multicolumn{6}{l}{\textbf{Internal Memory Construction and Experience Evolution: Action Memory}} \\
\midrule

Retrieve-then-Steer~\cite{zhao2026retrievethensteeronlinesuccessmemory}
& \makecell[l]{$\pi_0$, $\pi_{0.5}$\\CogACT}
& \noaux
& \makecell[l]{VLAC\\Success mem.}
& Action prior
& \makecell[l]{Sim: LIBERO-10, SIMPLER\\Real: OpenArm, ALOHA-PiPER} \\

RT-Cache~\cite{kwon2025rtcachetrainingfreeretrievalrealtime}
& Retrieval-only
& \noaux
& \makecell[l]{DINOv2, SigLIP\\Vector DB}
& Action snippets
& Real: Franka Panda \\
\midrule

\rowcolor[gray]{0.92}
\multicolumn{6}{l}{\textbf{External Knowledge, Tool Use, and Skill Reuse: Example Retrieval}} \\
\midrule

RICL~\cite{sridhar2025ricladdingincontextadaptability}
& $\pi_0$-FAST
& SFT
& \makecell[l]{DINOv2\\FAISS}
& Demos
& Real: Franka \\

X-ICM~\cite{zhou2025exploringlimitsvisionlanguageactionmanipulations}
& Qwen2.5-72B
& \noaux
& Dynamics model
& Demos
& \makecell[l]{Sim: AGNOSTOS\\Real: xArm7} \\
\midrule

\rowcolor[gray]{0.92}
\multicolumn{6}{l}{\textbf{External Knowledge, Tool Use, and Skill Reuse: Prompt and Parameter Memory}} \\
\midrule

MAP-VLA~\cite{li2025mapvlamemoryaugmentedpromptingvisionlanguageaction}
& $\pi_0$
& Prompt tuning
& Prompt library
& Soft prompt
& \makecell[l]{Sim: LIBERO, LIBERO-Long\\Real: Galaxea A1} \\

VLA-Pro~\cite{si2026vlaprocrosstaskproceduralmemory}
& \makecell[l]{$\pi_{0.5}$, RDT\\X-VLA}
& LoRA
& LoRA bank
& Adapter
& \makecell[l]{Sim: RoboTwin, RLBench\\Real: UR7e} \\

Stellar VLA~\cite{wu2026continuallyevolvingskillknowledge}
& \makecell[l]{FiLM-ResNet50\\CLIP ViT-B/32}
& CIL SFT
& Knowledge space
& Skill
& \makecell[l]{Sim: LIBERO\\Real: AgiBot G1} \\
\midrule

\rowcolor[gray]{0.92}
\multicolumn{6}{l}{\textbf{External Knowledge, Tool Use, and Skill Reuse: Trajectory and Skill Priors}} \\
\midrule

OptimusVLA~\cite{li2026globalpriormeetslocal}
& $\pi_{0.5}$
& \noaux
& \makecell[l]{GPM\\LCM}
& \makecell[l]{Traj. prior\\Action hist.}
& \makecell[l]{Sim: LIBERO, CALVIN, RoboTwin 2.0\\Real: Galaxea R1 Lite} \\

SkillVLA~\cite{zhai2026skillvlatacklingcombinatorialdiversity}
& PaliGemma
& SFT + LoRA
& Coop. gate
& Skill
& Real: not reported \\

Long-VLA~\cite{fan2025longvlaunleashinglonghorizoncapability}
& MDT
& SFT
& Grounding DINO
& Phase mask
& \makecell[l]{Sim: L-CALVIN\\Real: UR5e} \\
\midrule

\rowcolor[gray]{0.92}
\multicolumn{6}{l}{\textbf{External Knowledge, Tool Use, and Skill Reuse: Knowledge RAG}} \\
\midrule

GeneralVLA~\cite{ma2026generalvlageneralizablevisionlanguageactionmodels}
& \makecell[l]{LLaVA\\SAM3}
& LoRA
& \makecell[l]{3DAgent\\HGM}
& \makecell[l]{Knowledge\\3D path}
& Sim: RLBench \\

Shake-VLA~\cite{khan2025shakevlavisionlanguageactionmodelbasedbimanual}
& GPT-4o
& \noaux
& \makecell[l]{FAISS RAG\\YOLOv8}
& Recipe
& Real: UR3, UR3e \\
\bottomrule
\end{tabular}
\end{adjustbox}
\vspace{-0.6em}
\end{table*}

\subsubsection{External Knowledge, Tool Use, and Skill Reuse}
\label{app:external_reuse}

\paragraph{Example retrieval.}
Example-retrieval methods condition the current policy on demonstrations or related tasks. RICL retrieves relevant trajectories for in-context adaptation, while cross-task in-context methods study how examples from other tasks can improve current manipulation without updating the full policy~\citep{sridhar2025ricladdingincontextadaptability,zhou2025exploringlimitsvisionlanguageactionmanipulations}. Their effectiveness depends on retrieval quality and on whether the selected example is compatible with the current scene, instruction, and embodiment.

\paragraph{Prompt and parameter memory.}
Prompt- and parameter-memory methods store reusable adaptation artifacts rather than full trajectories. MAP-VLA retrieves memory-augmented prompts, VLA-Pro preserves procedural information across tasks, and Stellar VLA maintains continually evolving skill and parameter knowledge~\citep{li2025mapvlamemoryaugmentedpromptingvisionlanguageaction,si2026vlaprocrosstaskproceduralmemory,wu2026continuallyevolvingskillknowledge}. These interfaces provide compact specialization, although the retrieved prompt or parameter block may encode assumptions that no longer hold in a changed environment.

\paragraph{Trajectory and skill priors.}
Trajectory- and skill-prior methods compose reusable motion or policy components. OptimusVLA combines global priors with local control, SkillVLA activates compositional skill modules, and Long-VLA retrieves or reuses long-horizon trajectory structure~\citep{li2026globalpriormeetslocal,zhai2026skillvlatacklingcombinatorialdiversity,fan2025longvlaunleashinglonghorizoncapability}. This direction can improve long-horizon execution and cross-task transfer, but it requires reliable interfaces between high-level skill selection and low-level action generation.

\paragraph{Knowledge RAG.}
Knowledge-RAG methods retrieve symbolic or textual information that is not contained in the current policy input. GeneralVLA augments action generation with generalizable task knowledge, while Shake-VLA retrieves external knowledge for bimanual manipulation~\citep{ma2026generalvlageneralizablevisionlanguageactionmodels,khan2025shakevlavisionlanguageactionmodelbasedbimanual}. Knowledge retrieval can improve semantic generalization, but retrieved instructions must still be grounded in the current geometry, robot capabilities, and execution state.

Across these five families, deployment-time intelligence can be viewed
as the coordinated management of computation, reliability, feedback,
and reusable state around a base VLA policy. The taxonomy organizes
works by their substantive deployment-time roles. Methods spanning
multiple roles may be cross-listed, while each work is discussed
primarily under its main technical contribution. Practical VLA agents
are therefore likely to combine several mechanisms. A reasoning module may query memory, a verifier may trigger replanning, and feedback adaptation may write validated experience for later retrieval. The full design problem is therefore not only to improve individual modules, but also to define reliable interfaces and information flow across the complete execution timeline.

\section{Benchmark}
\label{app:benchmark}

The methods reviewed in this survey are evaluated on a diverse set of
robot manipulation benchmarks. These benchmarks differ substantially
in task horizon, language complexity, environmental diversity,
embodiment, and the type of generalization being tested. To keep the
method-level tables readable, benchmark citations are consolidated in
this section rather than repeated in every evaluation cell.

\subsection{General Manipulation and Policy Evaluation}
\label{app:general_benchmarks}

LIBERO~\citep{liu2023liberobenchmarkingknowledgetransfer} is one of the
most widely used benchmarks for VLA evaluation. It contains multiple
language-conditioned manipulation suites designed to study the transfer
of object, spatial, goal, and procedural knowledge. Most VLA studies
report average task success over one or more LIBERO suites, although
differences in training demonstrations, evaluation seeds, action
representations, and termination criteria can affect the resulting
scores. LIBERO-Plus~\citep{fei2025liberoplusindepthrobustnessanalysis}
and LIBERO-PRO~\citep{zhou2026liberoprorobustfairevaluation} extend this
setting toward more demanding robustness and generalization tests,
including perturbations intended to reduce the influence of
memorization and benchmark-specific shortcuts.

SIMPLER~\citep{li2024evaluatingrealworldrobotmanipulation} evaluates
generalist manipulation policies in simulated environments constructed
to reproduce common policy inputs, control interfaces, and task
conditions. In addition to task success, its evaluation protocol
examines whether the relative ranking and behavioral tendencies of
policies remain consistent across evaluation settings. RLBench
~\citep{james2019rlbenchrobotlearningbenchmark} provides a broader
collection of vision-guided manipulation tasks with varied object
configurations, observations, and task difficulties. It has been used
for reinforcement learning, imitation learning, multi-task learning,
and few-shot manipulation.

The ManiSkill family provides scalable environments for generalizable
robot manipulation. ManiSkill~\citep{mu2021maniskillgeneralizablemanipulationskill}
and ManiSkill2~\citep{gu2023maniskill2unifiedbenchmarkgeneralizable}
cover diverse manipulation skills, objects, observations, and control
settings. ManiSkill3~\citep{tao2025maniskill3gpuparallelizedrobotics}
further emphasizes GPU-parallelized simulation and rendering, enabling
large-scale evaluation over heterogeneous manipulation environments.
RoboCasa~\citep{nasiriany2024robocasalargescalesimulationeveryday}
instead focuses on everyday household manipulation, with diverse
kitchen scenes, objects, appliances, and compositional tasks.

\subsection{Long-Horizon, Reasoning, and Generalization}
\label{app:long_horizon_benchmarks}

CALVIN~\citep{mees2022calvinbenchmarklanguageconditionedpolicy} evaluates
language-conditioned policy learning over long-horizon task sequences.
Its common evaluation protocol measures how many consecutively
specified subtasks a policy completes, thereby testing skill
composition and error accumulation rather than isolated short-horizon
success. L-CALVIN, introduced with
Long-VLA~\citep{fan2025longvlaunleashinglonghorizoncapability}, extends
this setting toward longer and more complex task sequences.

VLABench~\citep{zhang2024vlabenchlargescalebenchmarklanguageconditioned}
places greater emphasis on language understanding, spatial relations,
world knowledge, physical reasoning, and multi-stage planning. Its task
categories include both primitive manipulation and composite tasks
whose solutions require satisfying prerequisite conditions or
interpreting implicit instructions. It is therefore particularly
relevant to methods that introduce explicit reasoning, visual goals,
trajectory planning, or knowledge retrieval.

RoboTwin~\citep{mu2025robotwindualarmrobotbenchmark} provides
coordinated dual-arm manipulation tasks together with generative
digital-twin data. RoboTwin
2.0~\citep{chen2025robotwin20scalabledata} expands the task and object
coverage and introduces stronger domain randomization over scene
appearance, clutter, language, and physical configurations. It is
frequently used to evaluate whether VLA methods remain robust under
environmental variation and coordinated bimanual control.

Additional benchmarks address policy evaluation under varied task and
environment distributions. PolaRiS
~\citep{jain2025polarisscalablerealtosimevaluations} provides scalable
evaluation settings for generalist policies, while Genie Sim
3.0~\citep{yin2026geniesim30} supports high-fidelity evaluation for
humanoid manipulation. Push-T
~\citep{florence2021implicitbehavioralcloning,chi2024diffusionpolicyvisuomotorpolicy}
and ToolHang~\citep{mandlekar2021matterslearningofflinehuman} are
commonly used contact-rich or trajectory-sensitive tasks.
Meta-World~\citep{yu2021metaworldbenchmarkevaluationmultitask} provides
a standardized collection of multi-task manipulation environments.

\subsection{Safety, Memory, and Specialized Evaluation}
\label{app:specialized_benchmarks}

Several recent benchmarks target deployment-time capabilities that are
not fully captured by aggregate task success. SafeLIBERO, introduced
with VLSA~\citep{hu2025vlsa},
augments manipulation tasks with safety constraints and unsafe
conditions. Safety-CHORES, introduced with
SafeVLA~\citep{zhang2026safevla},
evaluates whether policies can complete tasks while respecting
state- and action-level safety requirements. These settings are useful
for studying failure detection, safety layers, constrained action
generation, and execution intervention.

RoboMemArena
~\citep{lei2026robomemarenacomprehensivechallengingrobotic} evaluates
long-horizon and memory-dependent manipulation in which information
observed earlier must be retained and used after substantial temporal
delay. It includes task annotations and long trajectories that support
the analysis of context memory, episodic memory, retrieval, and
cross-step state reuse. Other method-specific suites, such as
Discoverse-L~\citep{liu2025evovlaselfevolvingvisionlanguageactionmodel},
LIBERO-SOMA
~\citep{li2026somastrategicorchestrationmemoryaugmented}, and
AGNOSTOS~\citep{zhou2025exploringlimitsvisionlanguageactionmanipulations},
extend existing environments to study online improvement, memory-based
adaptation, and cross-task generalization.

Because these benchmarks evaluate different capabilities under
different protocols, their numerical results should not be interpreted
as directly comparable. Even within the same benchmark, studies may
use different policy backbones, training data, action horizons,
observation configurations, numbers of rollouts, and success
definitions. Benchmark names in
Tables~\ref{tab:thinking_summary}--\ref{tab:deployment_state_reuse_summary} therefore
identify the evaluation setting rather than a common quantitative scale
across all reviewed methods.

\section{Further Discussion and Open Questions}
\label{app:open_questions}

\subsection{How Should Deployment-Time Mechanisms Be Composed and Arbitrated?}
\label{app:composition_arbitration}

Recent VLA systems increasingly combine multiple deployment-time
mechanisms rather than improving an isolated component. OneTwoVLA
integrates fast action generation and slower explicit reasoning within
a unified model and switches between them at critical execution
moments~\citep{lin2025onetwovla}. Critic-in-the-Loop instead separates
global reasoning, reactive VLA control, and visual monitoring, allowing
a lightweight critic to retain control under routine execution and
trigger expensive replanning when stagnation or failure is
detected~\citep{yi2026critic}. SOMA further combines memory retrieval,
failure attribution, tool orchestration, and asynchronous memory
consolidation around a frozen policy~\citep{li2026somastrategicorchestrationmemoryaugmented},
while Harness VLA treats a frozen VLA as a retryable contact-rich
primitive and composes it with analytic primitives and execution
memory~\citep{zhang2026harnessvlasteeringfrozen}. These systems demonstrate that
thinking, verification, adaptation, and memory can play complementary
roles within the same execution loop.

However, current composition strategies remain largely system-specific.
Different methods use different control hierarchies, state
representations, triggering signals, and rules for transferring control
between the policy, planner, critic, memory system, and low-level
controller. A general deployment framework must therefore determine
which component has execution authority, how conflicting recommendations
are resolved, and what information should be exchanged across modules.
For example, a reasoning module may propose a new subgoal while a
verifier rejects the corresponding action, or a retrieved trajectory
may conflict with current sensory feedback. Independently useful
modules may also produce repeated replanning, oscillatory switching, or
unacceptable accumulated latency when composed. Future work should
define explicit module contracts and arbitration rules, and should
evaluate not only the capability of each component in isolation but
also the reliability of state transfer and control handoffs across the
complete execution loop.

\subsection{When and Where Should a VLA Spend Deployment-Time Compute?}
\label{app:compute_allocation}

Existing methods allocate additional deployment-time computation along
different dimensions. OneTwoVLA invokes explicit reasoning only at
selected task stages~\citep{lin2025onetwovla}, while
Critic-in-the-Loop activates a slower VLM when its visual critic detects
anomalous execution~\citep{yi2026critic}. VLA-ATTC uses uncertainty to
trigger additional candidate generation and relative action
comparison~\citep{li2026vlaattc}. Other methods allocate computation by
changing how much of an action sequence is executed before the policy
is queried again. Dynamic Execution Commitment verifies the reliable
prefix of a predicted action chunk~\citep{chen2026dynamic}, whereas
Adaptive Action Chunking uses action uncertainty to balance
responsiveness against temporal consistency~\citep{liang2026adaptive}.
Together, these results suggest that fixed reasoning depth, candidate
budgets, and execution horizons are poorly matched to the
state-dependent difficulty of robot interaction.

The broader open problem is therefore not merely whether additional
test-time computation improves performance, but how a finite deployment
budget should be distributed across competing operations. At a given
step, compute may be spent on deeper reasoning, additional action
candidates, higher-resolution perception, verifier calls, world-model
rollouts, or more frequent closed-loop replanning. These choices are
coupled: generating more candidates increases verification cost, while
shortening the execution horizon increases policy-call frequency but
allows earlier use of new feedback. Future systems need a joint
allocation policy that estimates both the expected value and cost of
each intervention. Such a policy must also account for the action
generator, since autoregressive, diffusion, and flow-based policies have
different sampling costs and failure characteristics. An important
question is whether a common signal, such as uncertainty, predicted
progress, or representation sufficiency, can reliably allocate compute
across these heterogeneous mechanisms, or whether each intervention
requires its own calibrated trigger.

\subsection{How Should Deployment-Time Improvements Be Evaluated and Attributed?}
\label{app:evaluation_attribution}

Reliable attribution is difficult because deployment-time methods often
change several factors simultaneously. RoboMonkey combines action
sampling, perturbation, proposal aggregation, and VLM-based
verification~\citep{kwok2025robomonkey}, while CoVer-VLA jointly scales
instruction reformulation, candidate generation, and contrastive
verification~\citep{kwok2026scaling}. VLA-ATTC similarly couples an
uncertainty trigger, additional sampling, and a relative action
critic~\citep{li2026vlaattc}. Agentic systems such as SOMA and Harness
VLA introduce still broader combinations of memory, orchestration,
failure handling, and analytic primitives
simultaneously~\citep{li2026somastrategicorchestrationmemoryaugmented,zhang2026harnessvlasteeringfrozen}.
Consequently, a higher final success rate does not by itself establish
whether the gain arises from a better decision signal, additional
sampling, a larger compute budget, stronger auxiliary models, recovery
logic, or implementation details.

Evaluation protocols themselves can also obscure attribution.
The vla-eval reproducibility study identifies dependency conflicts,
underspecified termination behavior, undocumented preprocessing, and
hidden normalization statistics as sources of silently different
results across implementations~\citep{choi2026vlaevalunifiedevaluationharness}. Future
evaluation should therefore use matched base policies and explicitly
report candidate counts, policy and auxiliary-model calls, execution
horizons, wall-clock latency, hardware cost, and robot interaction
steps. Component ablations should be complemented by interaction
ablations that test whether two modules provide additive, redundant, or
conflicting effects. Complete execution traces should record candidate
actions, verifier scores, triggering decisions, memory accesses,
feedback events, and recovery operations, enabling replay and
counterfactual comparison under a shared trajectory. These practices
would separate genuine methodological improvements from additional
compute, favorable protocol choices, and hidden engineering advantages.

\end{document}